\documentclass[]{LeafLabLaTexTemplate}
\input{preamble}

\usepackage{amsmath,amsfonts,bm}

\def\eqref#1{equation~\ref{#1}}

\def\1{\bm{1}}

\DeclareMathAlphabet{\mathsfit}{\encodingdefault}{\sfdefault}{m}{sl}
\SetMathAlphabet{\mathsfit}{bold}{\encodingdefault}{\sfdefault}{bx}{n}

\usepackage{url}
\usepackage{wrapfig}
\usepackage{xspace}
\graphicspath{{figures/}{./}}

\newcolumntype{Y}{>{\centering\arraybackslash}X}
\newif\ifaddtitlelogo
\addtitlelogofalse

\newcommand{\CMSCALE}{0.85}
\newcommand{\NOSCALE}{0.78}
\newcommand{\yes}{\scalebox{\CMSCALE}{\ding{51}}}
\newcommand{\no}{\textcolor{black!35}{\scalebox{\NOSCALE}{\ding{55}}}}
\newcommand{\na}{\textcolor{black!35}{---}}
\newcommand{\pmsd}[1]{{\scriptsize\ensuremath{\pm}#1}}
\newcommand{\twoknob}[2]{\begin{tabular}[c]{@{}l@{\quad}l@{}}#1 & #2\end{tabular}}
\newlength{\taskpanelht}
\newcommand{\taskpanel}[1]{%
  \parbox[c][\taskpanelht][c]{\linewidth}{\centering
    \IfFileExists{#1}%
      {\includegraphics[width=\linewidth,height=\taskpanelht,keepaspectratio]{#1}}%
      {\fboxsep2pt\fbox{\parbox[c][\dimexpr\taskpanelht-2\fboxsep-2\fboxrule\relax][c]%
        {\dimexpr\linewidth-2\fboxsep-2\fboxrule\relax}%
        {\centering\scriptsize\textcolor{gray}{#1}}}}}}

\newcommand{\DomainADEPT}{\textup{DomainADEPT}\xspace}

\newtcolorbox{takeaway}{enhanced, breakable, colback=absbg, colframe=leafblue,
  boxrule=0pt, leftrule=2.5pt, arc=0pt, outer arc=0pt,
  left=6pt, right=6pt, top=4pt, bottom=4pt, before skip=6pt, after skip=6pt,
  fontupper=\small}

\title{Demystifying Cross-Domain Policy Adaptation with World Models}

\author[1]{Chenyang Cao}
\author[1]{Yifan Ruan}
\author[2]{Ali Pesaranghader}
\author[1]{Igor Gilitschenski}
\author[1]{Nicholas Rhinehart}

\affiliation[1]{University of Toronto}
\affiliation[2]{LG Electronics, Toronto AI Lab}

\abstract{
Cross-domain policy adaptation seeks to reuse source-domain knowledge under dynamics shifts with limited target-domain interaction. Model-based methods address this problem by adapting source-pretrained world models, but we find that their apparent sample-efficiency advantage partly arises from value transfer: model-based methods often retain source-trained value functions, while model-free baselines learn critics from scratch. When we give model-free baselines the same source-trained critic, they initially adapt faster than their Dyna-style model-based counterparts. Our further analysis shows that dynamics ensembles and prior-guided data collection jointly improve Dyna-style adaptation, allowing it to outperform the model-free baseline on average. Guided by these findings, we propose \DomainADEPT, which improves model-based planning with two mechanisms: a dynamics ensemble that increases model accuracy, and ``tethered'' fine-tuning of the proposal policy that limits policy drift during data collection. Across four contact-rich manipulation tasks and one locomotion task, all requiring cross-domain transfer, \DomainADEPT achieves the highest average final performance among the evaluated methods under matched target-domain interaction budgets, improving average success by 25 percentage points over the strongest baseline. In sim-to-real experiments on two manipulation tasks, \DomainADEPT reaches $90$--$100\%$ success after 50 real-world episodes, compared with $50$--$65\%$ from the closest prior work.
}

\metadata[
\raisebox{-0.35em}{\includegraphics[width=0.05\linewidth]{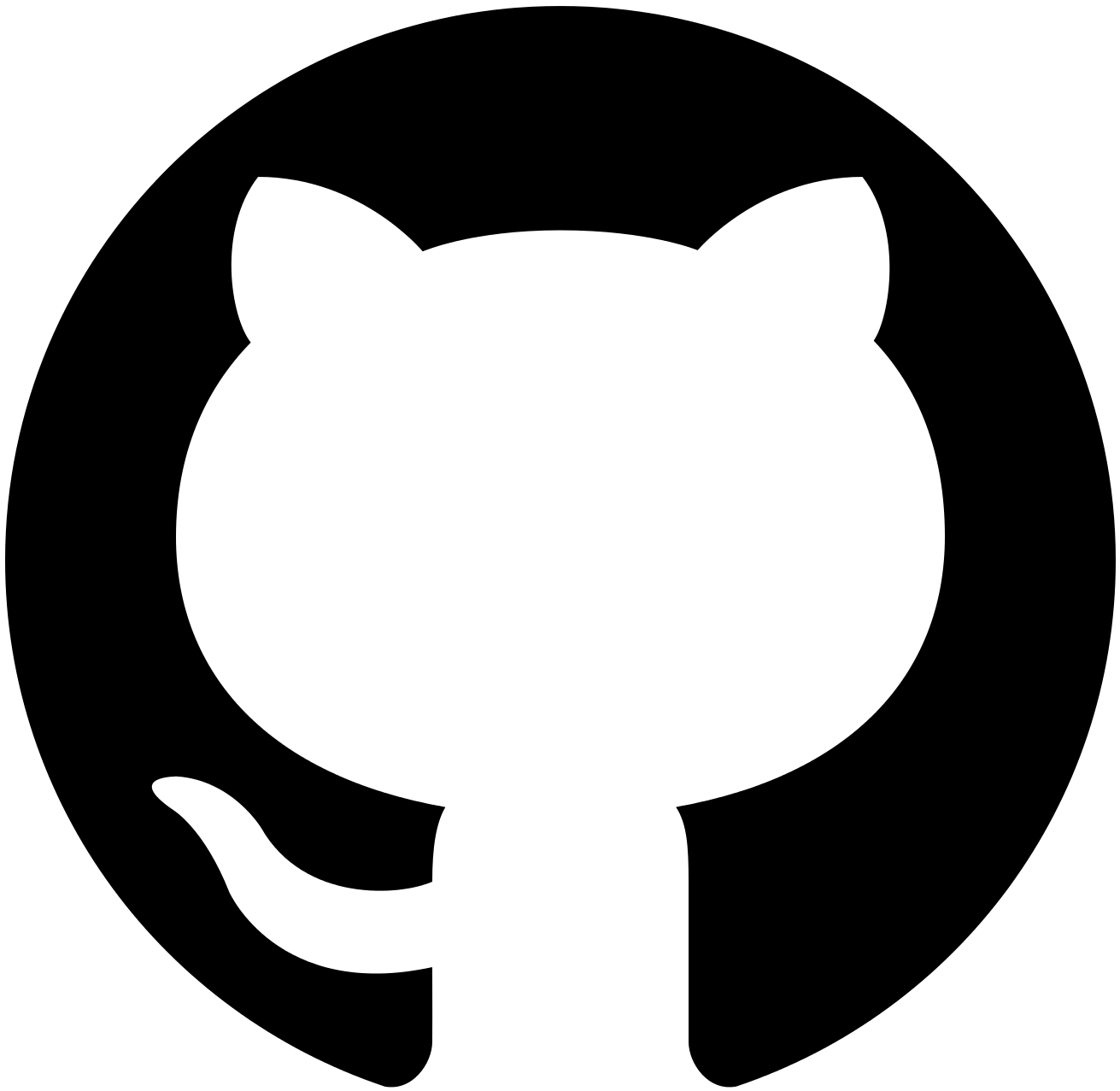}}~~ Project Website]{\href{https://sunlighted.github.io/DomainADEPT_web/}{\textbf{https://sunlighted.github.io/DomainADEPT}}
}
\begin{document}

\maketitle

\section{Introduction}
\label{intro}
Policies trained with reinforcement learning (RL) can suffer substantial performance degradation when deployed under dynamics that differ from those encountered during training~\citep{eysenbach2020off, liu2022dara}. Even when the task remains unchanged, differences in contact dynamics, friction, or actuator response can cause a previously successful policy to fail, particularly in contact-rich manipulation. Sim-to-real transfer is one important instance of this problem, where discrepancies between simulated and physical dynamics hinder deployment~\citep{tobin2017domain, peng2018sim, james2019sim, akkaya2019solving, andrychowicz2020learning}. We study cross-domain policy adaptation under such dynamics shifts: given abundant interaction in a source domain but only a limited interaction budget in a target domain, how can we best exploit source-domain knowledge to learn an effective target-domain policy?

Existing approaches to addressing the dynamics gap, such as domain randomization~\citep{tobin2017domain, peng2018sim} and system identification~\citep{ramos2019bayessim, memmel2024asid}, rely on a specified parametric family of dynamics. When this family does not adequately capture the target domain, a mismatch remains regardless of how the parameters are chosen. Model-based adaptation addresses this limitation by fine-tuning a source-pretrained world model using limited target-domain data and has emerged as a promising paradigm for cross-domain policy adaptation~\citep{levy2026simulation}.

Recent work has attributed the sample efficiency of model-based methods in part to their ability to adapt the world model using limited target-domain data~\citep{wang2021domain, levy2026simulation, lanier2026adapting, yang2026rise}. However, this attribution is confounded by an important difference in how value functions are used. In latent model-based methods, the dynamics model and value function operate over a shared learned representation, allowing the source-trained value function to be retained while the dynamics are adapted to the target domain. Model-free baselines, in contrast, are often trained with critics from scratch. It is unclear how much of the observed performance gap is attributable to the world model and how much comes from the value transfer in model-based methods, which we first aim to disentangle.

We study this question using a controlled cross-domain benchmark that isolates value transfer from world-model adaptation. We find that a substantial portion of the apparent sample-efficiency advantage of model-based adaptation comes from reusing the source value function, which model-free methods can also exploit. Initializing model-free baselines with the source critic allows them to adapt faster than their Dyna-style counterparts~\citep{sutton1991dyna, feinberg2018model}, suggesting that world models alone do not necessarily provide higher sample efficiency.

We next evaluate when a world model provides additional benefits after controlling for value transfer. Our Dyna-style experiments highlight two complementary factors: dynamics accuracy and prior-guided data collection. Combining a dynamics ensemble with a preference for the source policy allows Dyna-style adaptation to outperform its model-free counterpart on average. Model-based planning offers another way to use the world model while retaining prior behavior through a proposal policy~\citep{hansen2022temporal, hansen2024td}. Planning adapts quickly at first, but its progress slows or even plateaus later. To identify what limits planner performance, we examine the value function, dynamics model, and proposal policy separately. We find that dynamics error is the main limiting factor, while the value-update methods we test consistently reduce performance. Fine-tuning the proposal policy on target demonstrations improves adaptation, with further gains from regularizing it toward the source policy.

Based on these findings, we build \DomainADEPT: \textbf{Domain} \textbf{A}daptation with \textbf{D}ynamics \textbf{E}nsembles and \textbf{P}olicy \textbf{T}ethering. Following SimDist~\citep{levy2026simulation}, we transfer a source-pretrained world model while freezing the value head during adaptation. \DomainADEPT introduces two targeted modifications: (1) a dynamics ensemble to reduce predictive error, and (2) ``tethered'' policy fine-tuning, which incorporates target-domain information into the proposal policy while encouraging the planner to search regions supported by the training data of the dynamics and value functions. Under the same interaction budget, \DomainADEPT adapts fastest and achieves the highest success rates across all tasks among all model-free and model-based baselines, reaching an average $70\%$ success rate with a budget of 50k transitions. We further validate \DomainADEPT in sim-to-real adaptation on a physical robot, where it reaches $100\%$ success on Threading and $90\%$ on Square after 50 real-world episodes.

Our contributions are as follows. (1) We disentangle value transfer from the world model and show that transferring the source critic substantially improves model-free adaptation, allowing it to outperform the unmodified Dyna-style method. This identifies value transfer as an important confound in comparisons between model-free and model-based methods.
(2) We show that dynamics ensembles and action sampling biased towards an adapted prior policy (the source policy fine-tuned on target-domain demonstrations) provide complementary benefits in Dyna-style adaptation.
(3) We propose \DomainADEPT, which adds a dynamics ensemble and tethered proposal policy fine-tuning to model-based planning while leaving the value head frozen. Under the same target-domain interaction budget, \DomainADEPT improves success by $25$ percentage points over SimDist~\citep{levy2026simulation}, and it also outperforms SimDist in sim-to-real adaptation on two real-robot tasks.

\section{Related Work}
\label{relatedwork}

\subsection{Off-dynamics and cross-domain policy adaptation}
\label{sec:rela-sim2real}

Cross-domain policy adaptation addresses transition mismatches between source and target domains while keeping the task unchanged. Domain randomization perturbs source-domain dynamics during training to produce robust policies~\citep{tobin2017domain, peng2018sim, tiboni2023dropo, tiboni2024domain}. Its effectiveness depends on the choice of randomization range: a broad range may include implausible configurations, while a narrow one may fail to cover the target dynamics. Another approach uses target-domain data to correct for dynamics mismatch. \citet{eysenbach2020off} use domain classifiers to modify rewards and penalize transitions that are inconsistent across domains. \citet{liu2022dara} and \citet{niu2022trust} apply related ideas to offline and hybrid offline-online RL. Other methods filter or reweight source-domain samples using value functions~\citep{xu2023cross} or learned representations~\citep{lyu2024cross}. Rather than modifying rewards or data, \citet{da2026latent} freeze a pretrained skill-conditioned policy and adapt only its latent input using target rewards. These approaches adapt the reward, the data, or the policy input, and each relies on assumptions about the shift, such as target transitions remaining possible in the source domain or the target behavior already existing in the source policy's repertoire. Model-based adaptation instead updates a source-pretrained world model using limited target-domain data~\citep{yin2025rapidly, levy2026simulation}. Our work investigates what the world model contributes after controlling for value transfer and identifies the conditions under which it improves adaptation.

\subsection{Model-based reinforcement learning}
\label{sec:mbrl}

Model-based RL learns a dynamics model, often in a latent space, and uses it for decision-making~\citep{atkeson1997comparison, oh2017value, ha2018recurrent, hafner2019learning, zhang2019solar, hafner2020mastering, hafner2023mastering, hansen2022temporal, hansen2024td, fujimoto2025towards}. These methods fall into two families: Dyna-style methods and model-based planning. Dyna-style methods generate imagined rollouts to augment the data for policy and value learning~\citep{sutton1991dyna, janner2019trust, feinberg2018model, buckman2018sample}. Model-based planning methods instead query the model at test time, using model predictive control (MPC) to search for the best action at each step~\citep{williams2015model, nagabandi2018neural, ebert2018visual, chua2018deep, lowrey2018plan, wang2019exploring, chang2026surprising}.
These two approaches have not been systematically compared under dynamics shifts, particularly against model-free RL when the target interaction budget is limited.

\section{Problem Formulation}
\label{sec:preliminary}

We model each domain as a Markov decision process (MDP) $\mathcal{M} = (\mathcal{S}, \mathcal{A}, p, r, \gamma, \rho_0)$ with state space $\mathcal{S}$, action space $\mathcal{A}$, transition kernel $p(s' | s, a)$, reward function $r$, discount $\gamma \in [0,1)$ and initial state distribution $\rho_0$~\citep{sutton1998reinforcement}. Among the components of this tuple, the transition kernel $p$ (the environment dynamics) encodes the physics, including inertia, friction, contact stiffness and actuator response. The remaining components specify the task ($r$, $\gamma$, $\rho_0$) or the agent's interface to it ($\mathcal{S}$, $\mathcal{A}$). A policy $\pi(a | s)$ interacting with $p$ induces the discounted return $J_{p}(\pi) = \mathbb{E}_{\pi,p}[\sum_{t\ge0} \gamma^t r_t]$, and the value functions $V^{\pi}_{p}(s) = \mathbb{E}_{\pi,p}[\sum_{t\ge0} \gamma^{t} r_t \,|\, s_0 = s], Q^{\pi}_{p}(s,a) = \mathbb{E}_{\pi,p}[\sum_{t\ge0} \gamma^{t} r_t \,|\, s_0 = s, a_0 = a]$. The Bellman operator under $p$ is $\left(\mathcal{T}^\pi_{p}\,Q\right)(s,a) = r(s,a) + \gamma\,
\mathbb{E}_{s' \sim p(\cdot \mid s,a)}\!\left[\,Q\!\left(s',
\pi(s')\right)\right]$.

Our problem setting is to hold the task fixed and perturb only $p$. Following~\citet{kearns2002near, lobel2024optimal}, we instantiate two MDPs that share $(\mathcal{S}, \mathcal{A}, r, \gamma, \rho_0)$ and differ in their dynamics $p_s, p_t$. Interaction in the source domain ($p_s$) is cheap and unlimited, whereas interaction in the target domain ($p_t$) is scarce. Suppose we have access to the optimal policy $\pi_s^e$ and optimal value function under the environmental dynamics $p_s$. Since $\pi_s^e$ is optimized against $\mathcal{T}_{p_s}$ and the contact physics it presumes, executing it under $p_t$ generally incurs a performance drop: $\mathrm{gap}(\pi_s^e) = J_{p_s}(\pi_s^e) - J_{p_t}(\pi_s^e) > 0$, which we refer to as the dynamics gap. The goal is to obtain a near-optimal target policy $\pi^*_t$ by transferring the source policy and value function, using only a limited rollout budget in the target domain.

We compare three ways of leveraging source-domain data and using target-domain interaction: (i) \textbf{Model-free value-based RL}: Off-policy RL methods can reuse data stored in their replay buffer. They fit the critic directly on collected transitions: $\min_{Q} \mathbb{E}_{\mathcal{D}} [ (Q(s,a) - r - \gamma \bar{Q}(s', \pi(s')))^2]$, where $\bar{Q}$ is the target network, and improve the policy $\pi$ against it. (ii) \textbf{Dyna-style model-based RL}: Dyna-style methods additionally learn a dynamics model $\hat{p}_\theta(z' \mid z,a)$ in the latent space to generate data for RL training. They fit an approximate model $\hat{p}_\theta$ and use synthetic rollouts from $\hat{p}_\theta$ to supply extra transitions to the same value/policy update. (iii) \textbf{Model-based planning}: Model-based planning also learns a dynamics model $\hat{p}_\theta$ but uses it for action selection rather than for generating training data. The planner rolls out candidate action sequences, scores them using $\hat{r}_\kappa$ and terminal value $\hat{V}_\omega$, and optimizes them with MPPI or CEM~\citep{williams2015model}. Candidates are initialized from a proposal policy $\hat{\pi}_\eta$, and only the first optimized action is executed.

\section{Empirical Analysis of Bridging the Dynamics Gap}
\label{empirical}

To study adaptation under dynamics shifts, we establish a controlled benchmark across four contact-rich manipulation tasks from MimicGen~\citep{pmlr-v229-mandlekar23a} with sparse rewards. The source and target domains share the same task and success predicate but differ in selected physical parameters. This setup makes it cheap to evaluate each method over hundreds of episodes. It also keeps the state and visual observations identical across domains, allowing us to focus on adaptation to the dynamics gap.

To ensure a fair comparison of target-domain adaptation efficiency, all methods may use source-domain interaction to obtain their initial policies, while the target-domain interaction budget is held fixed across methods. Each method is also provided with 20 demonstrations in the target domain collected by a scripted expert. The demonstrations (about 2k transitions) are not counted against the interaction budget. We evaluate each method over at least 100 episodes and report the resulting success rate.

\subsection{Model-Free vs. Model-Based Adaptation: Do World Models Necessarily Lead to Improvements?}
\label{sec:mf-vs-mb}

\begin{table*}[t]
\centering
\caption{%
 \textbf{Value transfer strengthens model-free adaptation, while Dyna-style adaptation requires both a preference margin and a dynamics ensemble to surpass it. Model-based planning adapts fastest initially but shows limited further improvement.} Rows indicate the included components: $Q_{\text{source}}$ = transferred source critic; margin = value threshold the IBRL actor must exceed; dyn. ens. = dynamics ensemble. ``--'' denotes inapplicable components. SR is success rate at the matched $50$k target-transition budget. $N_n$ is the target steps to first reach $n\%$ success, measured from runs continued to $300$k; ``$>$300k'' indicates the threshold is never reached. TPA reports $N_{20}$ since no run reaches $50\%$. Cumulative success $\Sigma\,\text{SR}_{50k}=\sum_{t\in\{0,10\text{k},\dots,50\text{k}\}}\text{SR}(t)$ sums success over the six evaluations within the budget. All runs start from a source policy and use the same 20 target demonstrations.  
}
\label{tab:mf-vs-mb-budget}
\resizebox{\textwidth}{!}{%
\begin{tabular}{c ccc cc cc cc cc c}
\toprule
ID & \multicolumn{3}{c}{Component} & \multicolumn{2}{c}{Threading} & \multicolumn{2}{c}{Coffee}
& \multicolumn{2}{c}{Square} & \multicolumn{2}{c}{TPA}
& $\Sigma\,\text{SR}_{50k}\uparrow$ \\
\cmidrule(lr){2-4}\cmidrule(lr){5-6}\cmidrule(lr){7-8}\cmidrule(lr){9-10}\cmidrule(lr){11-12}\cmidrule(lr){13-13}
& $Q_{\text{source}}$ & Margin & Dyn Ens.
& $N_{50}/N_{80}\downarrow$ & SR$\uparrow$
& $N_{50}/N_{80}\downarrow$ & SR$\uparrow$
& $N_{50}/N_{80}\downarrow$ & SR$\uparrow$
& $N_{20}\downarrow$ & SR$\uparrow$
& (mean over tasks) \\
\midrule
\multicolumn{13}{l}{\emph{Model-free} (IBRL)}\\
MF-1 & $\no$ & $\no$ & --
& 175k/260k & 0.00 & 205k/$>$300k & 0.00 & 260k/$>$300k & 0.01 & $>$300k & 0.00 & 0.00 \\
MF-2 & $\yes$ & $\no$ & --
& 55k/90k & 0.48 & 90k/200k & 0.30 & 85k/190k & 0.29 & $>$300k & 0.02 & 0.83 \\
MF-3 & $\yes$ & $\yes$ & --
& 35k/80k & 0.67 & 65k/140k & 0.44 & 45k/155k & 0.51 & \textbf{250k} & 0.08 & 1.50 \\
\midrule
\multicolumn{13}{l}{\emph{Model-based: Dyna-style} (Dyna-IBRL)}\\
DY-1 & $\yes$ & $\no$ & $\no$
& 165k/$>$300k & 0.11 & $>$300k & 0.04 & 275k/$>$300k & 0.05 & $>$300k & 0.00 & 0.24 \\
DY-2 & $\yes$ & $\no$ & $\yes$
& 65k/120k & 0.28 & 200k/$>$300k & 0.04 & 105k/245k & 0.13 & $>$300k & 0.00 & 0.39 \\
DY-3 & $\yes$ & $\yes$ & $\no$
& 40k/120k & 0.58 & 70k/190k & 0.30 & 50k/160k & 0.52 & $>$300k & 0.01 & 1.43 \\
DY-4 & $\yes$ & $\yes$ & $\yes$
& 30k/\textbf{70k} & 0.71 & 50k/\textbf{135k} & 0.51 & 40k/\textbf{85k} & 0.60 & $>$300k & 0.01 & 1.80 \\
\midrule
\multicolumn{13}{l}{\emph{Model-based: planning} (SimDist)}\\
PL-1 & $\yes$ & -- & $\no$
& \textbf{5k}/90k & \textbf{0.76} & \textbf{15k}/$>$300k & \textbf{0.56} & \textbf{10k}/$>$300k & \textbf{0.67} & $>$300k & \textbf{0.15} & \textbf{2.86} \\
\bottomrule
\end{tabular}}
\end{table*}

We compare three approaches introduced in Sec.~\ref{sec:preliminary}. We first train an RL agent in the source domain to obtain a source expert policy $\pi_s^e$ and value function $Q_s^e$. For the model-free method, we use IBRL~\citep{hu2023imitation}, which fine-tunes the source expert on target demonstrations $\mathcal{D}_t$ as a prior $\mu$ and trains a critic $Q_\psi$ from scratch. At each step, the critic selects between the action of the learned actor $\pi_\phi$ and that of the prior. To make better use of the prior, we generalize this selection with a ``prior-preference margin'' $m \ge 0$: the actor's action is chosen only when the critic scores it higher than the prior's by more than $m$,
\begin{equation}
a^{m}_{\psi}(s) =
\begin{cases}
\pi_\phi(s), & Q_\psi\big(s,\pi_\phi(s)\big) > Q_\psi\big(s,\mu(s)\big) + m,\\[2pt]
\mu(s), & \text{otherwise,}
\end{cases}
\label{eq:ibrl-margin}
\end{equation}
and the original IBRL is recovered with $m=0$. This action selection occurs in two places, and the margin can be applied independently in each:
\begin{equation}
\underbrace{a_t = a^{m}_{\psi}(s_t)}_{\text{Rollouts}},
\qquad
\underbrace{y = r + \gamma\, Q_{\bar\psi}\!\big(s',\, a^{m}_{\bar\psi}(s')\big)}_{\text{TD target}}.
\label{eq:ibrl}
\end{equation}
Alg.~\ref{alg:margin} in the appendix gives pseudocode for both uses. For the model-based approaches, we collect a diverse source-domain dataset $\mathcal{D}_s^d$ using the source expert $\pi_s^e$ together with a set of sub-optimal policies $\{\pi_s^i\}_{i=1}^C$. This provides broader state-action coverage for world model training and allows both Dyna-style adaptation and model-based planning to start from the same pretrained world model.
We use $\Theta=\{E_\xi, \hat p_\theta,\hat r_\kappa, \hat V_\omega, \hat q_\psi, \pi_\eta\}$ to denote all trainable parameters of the encoder, dynamics, reward, value, Q-value, and policy heads. The world model is trained with value targets relabeled by the source expert $Q_s^e$ given in \cref{eq:simdist-distill}:

\begin{equation}
\begin{aligned}
\mathcal{L}(\Theta) = \sum_{i=0}^{H-1} \delta^{\,i} \Big[\;
&\underbrace{\Vert{}\hat{z}_{t+i+1} - \text{sg}(E_\xi(s_{t+i+1}))\Vert{}_2^2}_{\text{Dynamics loss}}
\;+\; \underbrace{c_1\, \ell(\hat{r}_{t+i},\, r_{t+i})}_{\text{Reward loss}} \\[3pt]
&+\; \underbrace{c_2\, \ell\big(\hat{v}_{t+i+1},\; Q^{e}_{s}(s_{t+i+1},\pi_s^e(s_{t+i+1}))\big)}_{\text{Value loss}}
\;+\; \underbrace{c_3\, \ell\big(\hat{q}_{t+i},\; Q^{e}_{s}(s_{t+i},a_{t+i})\big)}_{\text{Q-value loss}}\\[3pt]
&+\; \underbrace{c_4\, \mathbb{I}_e(a_{t+i})\, \Vert{}\pi_\eta(\text{sg}(z_{t+i})) - a_{t+i}\Vert{}_2^2}_{\text{Policy (or Proposal Policy) loss}} 
\;\Big],
\end{aligned}
\label{eq:simdist-distill}
\end{equation}
where $H$ is the rollout horizon, $\mathbb{I}_e(\cdot)$ indicates whether the action comes from the expert, $\ell$ denotes cross-entropy against a two-hot target obtained by linearly interpolating between the two nearest bins of a discretized scalar support~\citep{hansen2024td}, and $\delta=0.5$ discounts later rollout steps. After training, this world model is shared by both model-based variants so that the comparison isolates how the model is used rather than which model is used. Dyna-IBRL keeps training the dynamics and action-value heads while using the frozen policy head as the IBRL prior, then trains a separate actor against the critic. Planning follows SimDist~\citep{levy2026simulation}: it transfers the value head for online search and fine-tunes only the dynamics during adaptation.

\begin{figure*}[t]
\centering
\begin{minipage}[b]{0.41\textwidth}
\centering
\includegraphics[width=0.95\linewidth]{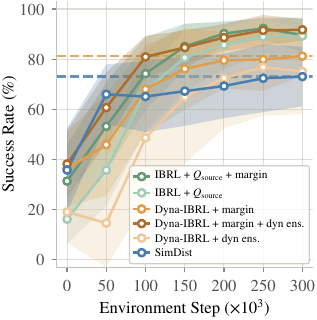}
\caption{%
  \textbf{Adding action sampling biased towards the prior and a dynamics ensemble allows Dyna-style adaptation to realize the advantages of the world model.} We report the mean success rates across Threading, Coffee and Square (10 seeds each). The blue and orange dashed lines mark the performance ceilings reached by SimDist and Dyna-IBRL + margin at 300k steps.
}
\label{fig:ceiling}
\end{minipage}\hfill
\begin{minipage}[b]{0.56\textwidth}
\centering
\includegraphics[width=0.95\linewidth]{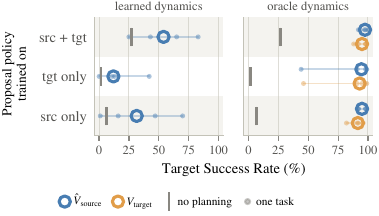}
\caption{%
  \textbf{Oracle dynamics enables high planning success on the target task while keeping the source value frozen.} ``Oracle dynamics'' replaces the learned world model with the target simulator. Proposal policies: ``src only'' is trained on the expert data from the source diverse dataset $\mathcal{D}_s^d$; ``tgt only'' is trained on the 20 target-domain demonstrations; ``src + tgt'' is the ``src only'' policy fine-tuned on the 20 target demonstrations. $\hat V_{\text{source}}$ is the value head trained jointly with the world model in its latent space, and $V_{\text{target}}$ is the critic of the target RL expert. Each point is the planning success under $\hat V_{\text{source}}$ or $V_{\text{target}}$ guidance.
}
\label{fig:oracle-dyn-diag}
\end{minipage}
\end{figure*}

Tab.~\ref{tab:mf-vs-mb-budget} shows that model-based methods adapt faster than the original IBRL under the default budget (DY-1 $>$ MF-1). Some prior work attributes this advantage to the ability of model-based methods to generate additional data through a world model, thereby improving sample efficiency~\citep{janner2019trust, lanier2026adapting}. However, this comparison also \emph{involves value transfer}. The world model carries a trained value function from the source domain, while IBRL initializes its critic from scratch. Any observed gap could be caused by the world model, the transferred value, or both. To separate them, we adapt IBRL to instead use a source expert critic $Q^e_s$ (denoted $Q_{\text{source}}$ in Tab.~\ref{tab:mf-vs-mb-budget}). This single change raises the cumulative success of model-free IBRL from 0 to 0.83, surpassing the basic Dyna-IBRL variant with the transferred source critic but without a margin or dynamics ensemble (MF-2 $>$ DY-1). Nonetheless, after controlling for value transfer, the best variant of model-based Dyna-style adaptation still leads (DY-4 $>$ MF-3). This ordering at the 50k budget is unchanged when the model-free baseline also receives a source-pretrained encoder (App.~\ref{app:encoder-control}). In the next section, we investigate what drives this residual advantage and under what conditions it emerges.

\begin{takeaway}
\textbf{Takeaway 1:} A large part of the apparent advantage of model-based adaptation comes from transferring the source value, not from the world model. Given the same source critic, model-free IBRL outperforms the unmodified Dyna-style method. Comparisons between model-free and model-based adaptation should therefore control for value transfer.
\end{takeaway}

\subsection{What Makes Dyna-Style Adaptation Work: Accurate Dynamics and Prior-Guided Data Collection}
\label{sec:two-conditions}

\begin{figure*}[t]
\centering
\begin{minipage}[t]{0.453\textwidth}
\captionsetup{type=table}
\centering
\caption{%
  \textbf{The margin helps primarily through data collection rather than TD target construction.}
  The prior-preference margin requires the RL actor's estimated value to exceed the prior's by at least $m$. It is applied in the channels marked $\yes$ and zeroed elsewhere. ``SR@50k'' is the success rate of DY-4 on Threading at a budget of 50k transitions. ``Win rate'' is the fraction of steps at which the RL actor wins the argmax, reported separately for collection and for the backup and averaged over 0--50k steps.
}
\footnotesize
\setlength{\tabcolsep}{4pt}
\resizebox{\linewidth}{!}{%
\footnotesize
\begin{tabular}{@{}cccccc@{}}
\toprule
\multicolumn{2}{c}{Margin applied in} & & & \multicolumn{2}{c}{Win rate} \\
\cmidrule(lr){1-2}\cmidrule(lr){5-6}
Rollouts & TD target & SR@50k & $N_{50}\downarrow$ & Collect & Backup \\
  \midrule
  $\yes$ & $\yes$ & 0.711 & 30k & 0.156 & 0.113 \\
  $\yes$ & $\no$  & 0.733 & 35k & 0.116 & 0.815 \\
  $\no$  & $\yes$ & 0.535 & 50k & 0.672 & 0.076 \\
  $\no$  & $\no$  & 0.282 & 65k & 0.715 & 0.786 \\
\bottomrule
\end{tabular}}
\label{tab:margin-channel}
\end{minipage}\hfill
\begin{minipage}[t]{0.525\textwidth}
\captionsetup{type=table}
\centering
\caption{%
  \textbf{All tested value-update schedules reduce success relative to dynamics-only adaptation.} We report the mean target success rate at the end of the target budget for five schedules across 10 seeds: (i) only dynamics adapted for 100k steps (SimDist); (ii) value and dynamics adapted jointly for 100k steps; (iii) value $\rightarrow$
  dynamics: after adapting value for 100k steps, adapt dynamics for 100k steps; (iv) dynamics $\rightarrow$ value: after adapting dynamics for 100k steps, adapt value for 100k steps; (v) marginal value: the value head nudged with a small residual instead of refit.
  }
\setlength{\tabcolsep}{3pt}
\resizebox{\linewidth}{!}{%
\footnotesize
\begin{tabular}{@{}lccccc@{}}
\toprule
Schedule & Threading & Square & Coffee & TPA & mean \\
\midrule
Dynamics only
  & \textbf{78.7} & \textbf{72.6} & \textbf{60.2} & \textbf{16.2} & \textbf{56.9} \\
Joint adapt
  & 0.0 & 2.5 & 0.0 & 0.0 & 0.6 \\
Value $\to$ Dynamics
  & 0.0 & 0.5 & 0.0 & 0.0 & 0.1 \\
Dynamics $\to$ Value
  & 0.3 & 0.0 & 4.0 & 0.0 & 1.1 \\
Marginal value adapt
  & 16.3 & 0.0 & 0.0 & 0.0 & 4.1 \\
\bottomrule
\end{tabular}}
\label{tab:value-adapt}
\end{minipage}
\end{figure*}

We first ask whether reducing dynamics error alone is sufficient to close the remaining gap between model-based and model-free adaptation. We replace the single dynamics model in Dyna-IBRL with an ensemble to improve predictive accuracy. However, even with this change, Dyna-IBRL still underperforms IBRL, especially early in adaptation (MF-2 $>$ DY-2). The variant without a margin in either the rollouts or the TD target (Tab.~\ref{tab:margin-channel}) provides a clue to this behavior. Early in adaptation, Dyna-IBRL relies heavily on the newly initialized RL actor for both data collection and TD backup. As a result, imagined rollouts in the world model do not directly benefit from the prior actor during this stage and can instead slow down adaptation. This motivates us to introduce a preference margin $m$, which requires the learned actor to outperform the prior by at least $m$ before replacing it. After sweeping $m$ (see App.~\ref{sec:tuning}), we apply the margin to both data collection and TD target construction. Tab.~\ref{tab:margin-channel} further shows that its main benefit comes from controlling the data distribution rather than from modifying the bootstrap target: setting $m=0$ in the TD target alone has little effect, while removing it from target-environment interaction and imagined rollouts degrades performance and increases $N_{50}$ from 30k to 50k. These results indicate that maintaining sufficient reliance on the prior during early adaptation is important primarily because it keeps the collected and imagined data closer to the prior distribution. The comparison between ``IBRL + $Q_{\text{source}}$ + margin'' and ``Dyna-IBRL + margin + dyn ens.'' in Fig.~\ref{fig:ceiling} and Tab.~\ref{tab:mf-vs-mb-budget} (DY-4 $>$ MF-3) shows that only after combining both components does Dyna-IBRL outperform its model-free counterpart, revealing the benefit of the world model.

The preference margin alone, however, is not sufficient: without the dynamics ensemble, Dyna-IBRL still fails to outperform IBRL, as shown in Fig.~\ref{fig:ceiling} and Tab.~\ref{tab:mf-vs-mb-budget} (MF-3 $>$ DY-3). The dashed curves in Fig.~\ref{fig:ceiling} further show that Dyna-IBRL eventually plateaus at $80\%$, indicating that dynamics error limits its continued improvement even after the early-stage data-collection issue is addressed. We observe the same behavior in SimDist, where the performance of model-based planning also saturates under an inaccurate world model. These results show that model inaccuracy limits model-based adaptation: the margin improves how the model is used, but accurate dynamics are still required for imagined rollouts to provide useful learning signals.

Taken together, these results show that the advantage of world-model-based adaptation depends on two complementary conditions. The margin keeps early data collection and bootstrapping sufficiently close to the prior, preventing a newly initialized actor from dominating adaptation before it becomes reliable. The dynamics ensemble, in turn, improves the accuracy of imagined rollouts and prevents model error from limiting later-stage performance. Neither component alone is sufficient: the margin without accurate dynamics leaves the model-error ceiling unchanged, while improved dynamics without the margin cannot fully benefit from the prior during early adaptation. Their combination is what allows Dyna-IBRL to surpass the corresponding model-free baseline.

\begin{takeaway}
\textbf{Takeaway 2:} The world model helps Dyna-style adaptation only when two conditions hold together. Data collection must stay close to the prior early in adaptation (preference margin), and the dynamics must be accurate enough that model error does not cap later performance (dynamics ensemble). Neither condition alone is sufficient.
\end{takeaway}

\subsection{What Factors Affect Model-Based Planning?}
\label{sec:planner-adapt}

Sec.~\ref{sec:two-conditions} identifies dynamics accuracy and prior-guided data collection as complementary factors in Dyna-style adaptation. We next ask whether these findings also govern model-based planning. Although SimDist achieves the highest cumulative success within the 50k interaction budget, it plateaus at a lower performance level than the strongest Dyna-style and model-free variants as the budget grows. We therefore examine which planner components account for SimDist's rapid early adaptation and which limit its later performance~\citep{levy2026simulation}.

We focus on three components: the terminal value $\hat V_\omega$ that ranks candidate trajectories, the dynamics $\hat p_\theta$ that rolls them out, and the proposal policy $\pi_\eta$ that seeds them. We leave the reward head $\hat r_\kappa$ unchanged because it carries no signal under sparse reward. Because these components share an encoder $E_\xi$, we freeze the remaining modules when adapting each component to isolate its effect under the same planning procedure.

\begin{wrapfigure}{r}{0.33\textwidth}
\vspace{-\baselineskip}
\centering
\includegraphics[width=\linewidth]{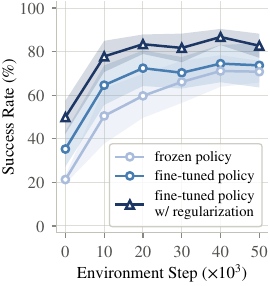}
\caption{%
  \textbf{Target demonstrations improve proposal initialization, and regularizing toward the source policy provides a further gain.} We report the mean target success rate averaged over Threading, Coffee and Square, with the planner's proposal policy (a) frozen at the source expert, (b) fine-tuned on the target demonstrations without regularization, and (c) fine-tuned with regularization toward the source policy.
}
\label{fig:policy-warmup}
\vspace{-\baselineskip}
\end{wrapfigure}

Sec.~\ref{sec:mf-vs-mb} shows that transferring the source critic $Q^e_s$ provides a large gain for IBRL. Since a gap between the source and target values still exists, adapting the value to the target domain is a natural way to improve performance. However, Tab.~\ref{tab:value-adapt} shows that every schedule we test degrades performance: value first, dynamics first, and the two jointly; a deliberately marginal update only interpolates toward the failure rather than avoiding it. Across the schedules, adapting the value head substantially reduces planner success relative to dynamics-only adaptation. These findings are consistent with those from SimDist~\citep{levy2026simulation}, suggesting that retaining the source value function is preferable to adapting it under our adaptation protocol.

A simple oracle experiment (Fig.~\ref{fig:oracle-dyn-diag}) further shows that the unadapted source-transferred value is sufficient to achieve high planning performance with an accurate dynamics model. Replacing the learned dynamics with the target simulator substantially improves success, even though neither the source value nor the proposal policy is adapted. Under oracle dynamics, using the target value provides no clear additional benefit.

Regarding the proposal policy, Sec.~\ref{sec:two-conditions} suggests that it can affect planning performance by determining the distribution of candidate actions explored by the planner. Fig.~\ref{fig:policy-warmup} shows that target demonstrations improve over a frozen source proposal, while a direct update is less effective than an update regularized toward the source policy. This is consistent with the benefit of prior-guided data collection observed in Sec.~\ref{sec:two-conditions}. While the margin controls action selection during Dyna-style adaptation, the regularization before online planning encourages retention of source behavior while incorporating target demonstrations. As a result, the planner searches regions supported by the source training data, reducing the risk of relying on dynamics and value predictions in unfamiliar regions. Further analysis is provided in App.~\ref{sec:failures}.

\begin{takeaway}
\textbf{Takeaway 3:} In model-based planning, dynamics error is the main bottleneck. The frozen source value already supports high success under accurate dynamics, and every value-update schedule we test hurts. The proposal policy also matters: fine-tuning it on target demonstrations helps, and regularizing it toward the source policy helps further.
\end{takeaway}

\section{\DomainADEPT: Domain Adaptation with Dynamics Ensembles and Policy Tethering}
\label{sec:simadept}

Sec.~\ref{sec:planner-adapt} motivates three design choices. First, the value function should be kept frozen. Second, dynamics error determines the performance ceiling, so reducing it is a direct way to raise final performance. Third, the proposal policy must incorporate target demonstrations while staying tethered to the source, so that the dynamics and the value remain valid in the region the planner actually searches. Our method, \DomainADEPT, makes two modifications to SimDist~\citep{levy2026simulation}: a dynamics ensemble and a ``tether'' on the proposal policy. The value head remains frozen.

\paragraph{Plan-time dynamics ensemble.}
The $K$ dynamics heads are pretrained in the source domain with independent initialization and independently resampled training subsets obtained using Bernoulli masks, then fine-tuned on collected target transitions. At plan time, the planner rolls out on the mean prediction $\bar p_\theta(z,a)=\frac{1}{K}\sum_{i=1}^{K} \hat p_\theta^{\,i}(z,a)$ rather than on any single head. On Threading, ensemble-mean planning raises success from $82\%$ with a single model to $96\%$ (Sec.~\ref{sec:ablation}), consistent with the hypothesis that more accurate dynamics predictions benefit adaptation. We also test penalizing disagreement during planning and rewarding it during exploration, but neither has a meaningful effect (App.~\ref{sec:tuning}).

\paragraph{Tethered proposal policy fine-tuning.}
An obvious way to give the proposal policy target information is to clone the target demonstrations. Because the demonstrations are few and sparsely distributed, directly fitting a policy on these data causes it to forget behaviors within the original dense distribution~\citep{jain2026smooth}. Moreover, because the planner generates candidates by iteratively perturbing actions sampled from the proposal, a policy directly fine-tuned on a small target demonstration set may alter behavior on source states that remain useful for planning. The planner then visits states where the value lacks supervision, which leads to inaccurate value estimates. On the other hand, using the source-distilled policy without target fine-tuning adapts more slowly, as we discuss in Sec.~\ref{sec:planner-adapt}. We therefore penalize deviations from the source policy on the source dataset while fitting the target demonstrations:
\begin{equation}
\mathcal{L}(\eta) \;=\;
\underbrace{\mathbb{E}_{(s,a)\sim\mathcal{D}_t}\!\left[\lVert\pi_\eta(s)-a\rVert_2^2\right]}
           _{\text{Behavior Cloning}}
\;+\; \lambda \,
\underbrace{\mathbb{E}_{s\sim\mathcal{D}^d_s}\!\left[
  D\!\left(\pi_\eta(\cdot|s)\,\Vert\,\pi_s(\cdot|s)\right)\right]}
           _{\text{Policy Tethering}},
\label{eq:tether}
\end{equation}
where $\lambda$ is a hyperparameter, $\mathcal{D}^d_s$ is the source diverse dataset that the world model is trained on, and $\pi_s$ is the frozen policy trained on an expert subset of $\mathcal{D}^d_s$. We call this \emph{tethering} the proposal policy: it is free to move locally toward the target demonstrations, but is penalized for leaving the region on which the frozen dynamics and value heads are fitted. Here $D(\cdot\|\cdot)$ is a divergence between the adapted and source proposal policy distributions. We default to the squared $L_2$ distance $D = \lVert\pi_\eta(s) - \pi_s(s)\rVert_2^2$ and compare alternative choices in Sec.~\ref{sec:tether}.

The value and reward heads stay frozen at their source-distilled values throughout adaptation, and the encoder is frozen after source-domain training. Beyond the fixed set of target demonstrations, \DomainADEPT requires no target reward shaping, target expert, or access to $p_t$ at any point. All remaining architecture and optimization settings follow SimDist~\citep{levy2026simulation}.

\section{Evaluations}

We evaluate \DomainADEPT through experiments addressing four questions: (1) How does \DomainADEPT compare with existing adaptation methods under limited target interaction budgets? (2) How do dynamics ensembles and policy tethering contribute to adaptation performance? (3) How do the regularization formulation, reference actions, and state coverage affect policy tethering? (4) Do these gains transfer to sim-to-real adaptation on a physical robot?

\subsection{Cross-Domain Adaptation}
\label{sec:sim2sim}

\paragraph{Baselines.} We compare \DomainADEPT with six adaptation baselines. \textit{Model-free}: IBRL~\citep{hu2023imitation} uses critic-guided selection between prior and actor actions; RLPD~\citep{ball2023efficient} mixes demonstrations with online data; IQL~\citep{kostrikov2021offline} uses offline pretraining followed by online fine-tuning. \textit{Model-based}: Dyna-IBRL adds model-generated transitions to IBRL; Dyna-IBRL+SGFT~\citep{yin2025rapidly} additionally uses source-value reward relabeling; SimDist~\citep{levy2026simulation} is the framework underlying \DomainADEPT and our primary model-based baseline. We also report the zero-shot performance of a source policy trained with domain randomization (DR), whose ranges do not cover the target shifts. See App.~\ref{app:baselines} for implementation details.

\begin{figure*}[t]
\centering
\includegraphics[width=0.95\linewidth]{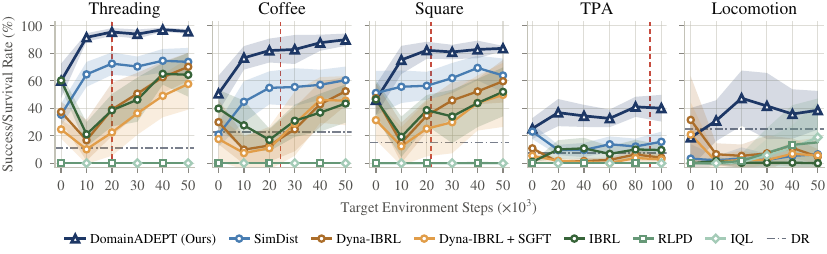}
\caption{%
  \textbf{\DomainADEPT achieves the highest adaptation performance across the five evaluated tasks.} The grey dash-dotted line is the domain-randomized source baseline. Shading is $\pm 1$ standard deviation across 10 seeds, and each point is an independent re-evaluation over 100 episodes. The red dashed line marks approximately 100 episodes of interaction for each manipulation task.
}
\label{fig:main-sim2sim}
\end{figure*}

We compare the methods on five tasks under a target-domain interaction budget of 50k steps per task, except for TPA, where we use 100k steps because its episodes are longer. Fig.~\ref{fig:main-sim2sim} reports performance throughout adaptation. \DomainADEPT adapts fastest and continues to improve within the allotted budget, reaching the highest average final success rate of approximately 70\%.

\label{exp}

\subsection{Component Ablation}
\label{sec:ablation}

\begin{figure*}[t]
\centering
\begin{minipage}[t]{0.3\textwidth}
  \vspace{0pt}
  \centering
  \includegraphics[width=0.98\linewidth]{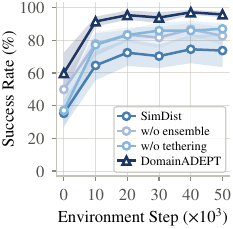}
  \captionof{figure}{%
    \textbf{Combining dynamics ensembles and policy tethering gives the best performance.} Recall that SimDist = \DomainADEPT without dynamics ensemble and policy tethering. The results are averaged over 10 seeds on Threading.
  }
  \label{fig:ablation_fig}
\end{minipage}\hfill
\begin{minipage}[t]{0.68\textwidth}
    \vspace{0pt}
    \centering
    \captionof{table}{%
\textbf{Variants of tethering formulations on Threading.} We compare regularization formulations, state coverage, and reference actions after 50k target-domain transitions. The default regularizes outputs toward the source policy on the full source dataset; variants use successful expert states or recorded actions. Coefficients are chosen to match the source-policy deviation $D_{\mathrm{src}}$ where possible. Results show mean $\pm$ one standard deviation across seeds, with 100 episodes per evaluation.      
    }
    \label{tab:ablation_table}
    \vspace{4pt}
    \footnotesize

        \resizebox{0.95\linewidth}{!}{%
      \begin{tabular}{@{}llcc@{}}
      \toprule
      Tether & Coefficient & $D_{\mathrm{src}}$ & SR (\%) @ 50k \\
      \midrule
      \multicolumn{4}{@{}l}{\emph{(i) Regularization formulations}}\\
      \quad Squared $L_2$ / KL (default)
                              & $\lambda{=}1$        & $0.025$ & \textbf{95.8} \pmsd{1.1} \\
      \quad Saturating (Hellinger$^2$)
                              & \twoknob{$\lambda{=}0.013$}{$\tau{=}0.03$} & $0.025$ & \textbf{96.0} \pmsd{1.4} \\
        \quad Trust region, tight  & \twoknob{$\lambda{=}0.3$}{$\epsilon{=}0.05$} & $0.027$ & 93.6 \pmsd{3.1} \\
        \quad Trust region, wide   & \twoknob{$\lambda{=}100$}{$\epsilon{=}0.20$} & $0.031$ & 82.9 \pmsd{5.9} \\
        \quad Parameter-space $L_2$ & $\lambda{=}0.25$      & $0.025$ & 72.1 \pmsd{6.1} \\
        \quad Weight decay          & $\mathrm{wd}{=}10^{-3}$ & $0.209$ & 77.7 \pmsd{8.7} \\
      \addlinespace[2pt]
      \multicolumn{4}{@{}l}{\emph{(ii) State coverage}}\\
      \quad Expert\,$\wedge$\,Success
                              & $\lambda{=}1$        & $0.026$ & 93.7\pmsd{3.7} \\
      \addlinespace[2pt]
      \multicolumn{4}{@{}l}{\emph{(iii) Reference actions}}\\
      \quad Recorded dataset action
                              & $\lambda{=}3$        & $0.154$ & 74.5 \pmsd{6.3} \\
      \quad Recorded, Expert\,$\wedge$\,Success
                              & $\lambda{=}30$       & $0.029$ & 78.7 \pmsd{6.0} \\
      \bottomrule
      \end{tabular}%
    }
  \end{minipage}
\end{figure*}
To answer Question (2), we ablate the two core components of \DomainADEPT, the dynamics ensemble and policy tethering, by removing each in turn (Fig.~\ref{fig:ablation_fig}). Tethering provides a substantial improvement at initialization, while the ensemble further improves performance both before and during online adaptation. The full method achieves the highest performance over the evaluated interaction budget, highlighting the complementary benefits of the two components.

\subsection{Policy Tethering Design Choices}
\label{sec:tether}

To answer Question (3), we compare different tethering designs in Tab.~\ref{tab:ablation_table}. We tune their coefficients to match the source-policy deviation $D_{\mathrm{src}}$ where possible (App.~\ref{app:tether}). Squared $L_2$, the saturating penalty, and the tight trust region achieve similar success rates ($95.8\%$, $96.0\%$, and $93.6\%$). A wider trust region performs worse ($82.9\%$), as does parameter-space $L_2$ ($72.1\%$). These results indicate that regularizing policy outputs works better than regularizing policy parameters.
State coverage and the choice of reference actions also matter. Restricting the tether to expert-success states while keeping source-policy outputs still achieves $93.7\%$, close to the default $95.8\%$. Replacing these outputs with recorded actions reduces success to $78.7\%$ on the same subset and $74.5\%$ on the full dataset. These results support using the source policy's output as the target. Broader coverage in the tethering dataset provides an additional performance gain and is required to achieve the best performance.

\subsection{Real-Robot Adaptation}
\label{sec:real}

\newcommand{\realphoto}[2]{%
  \begin{minipage}[t]{0.19\textwidth}\vspace{0pt}\centering
    \includegraphics[width=\linewidth]{#1}\\[1pt]
    {\footnotesize #2}
  \end{minipage}}
\begin{figure*}[t]
\centering
\realphoto{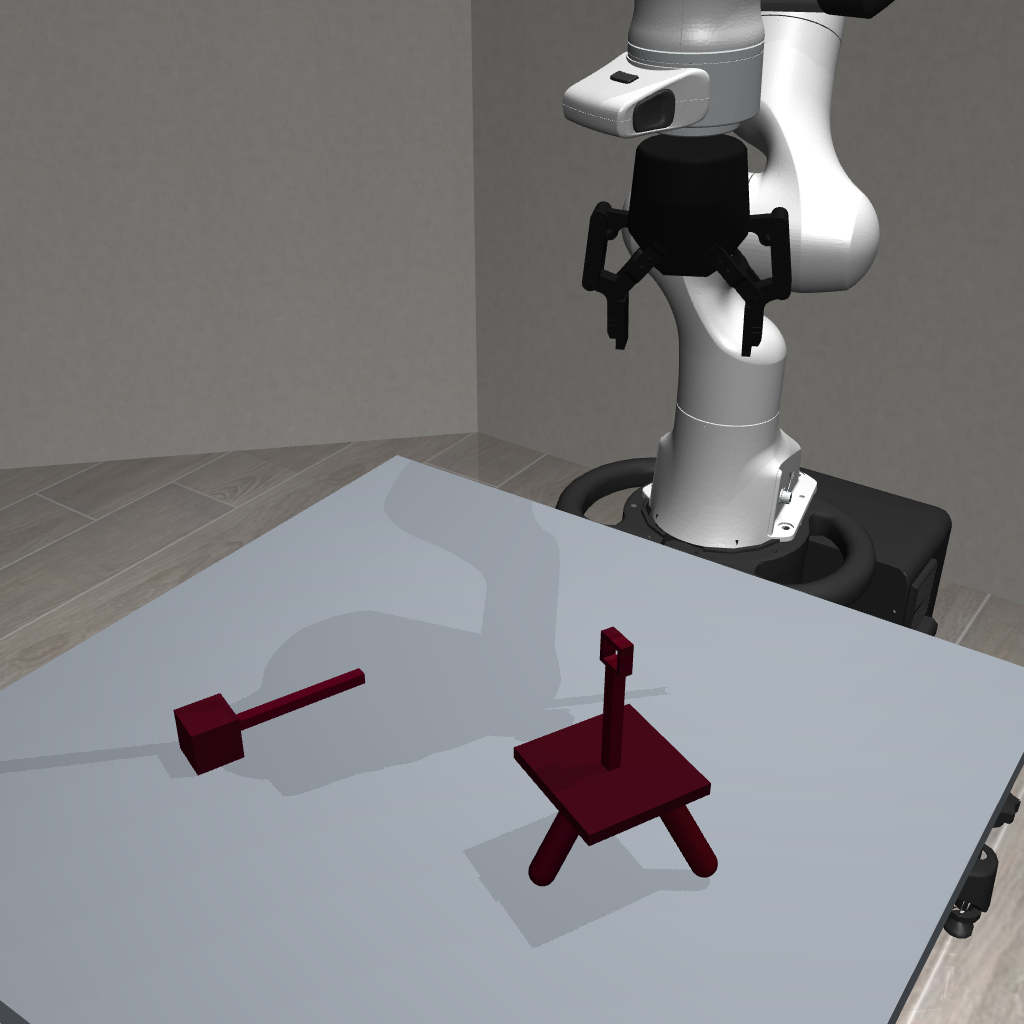}{Simulation}\hspace{3pt}%
\realphoto{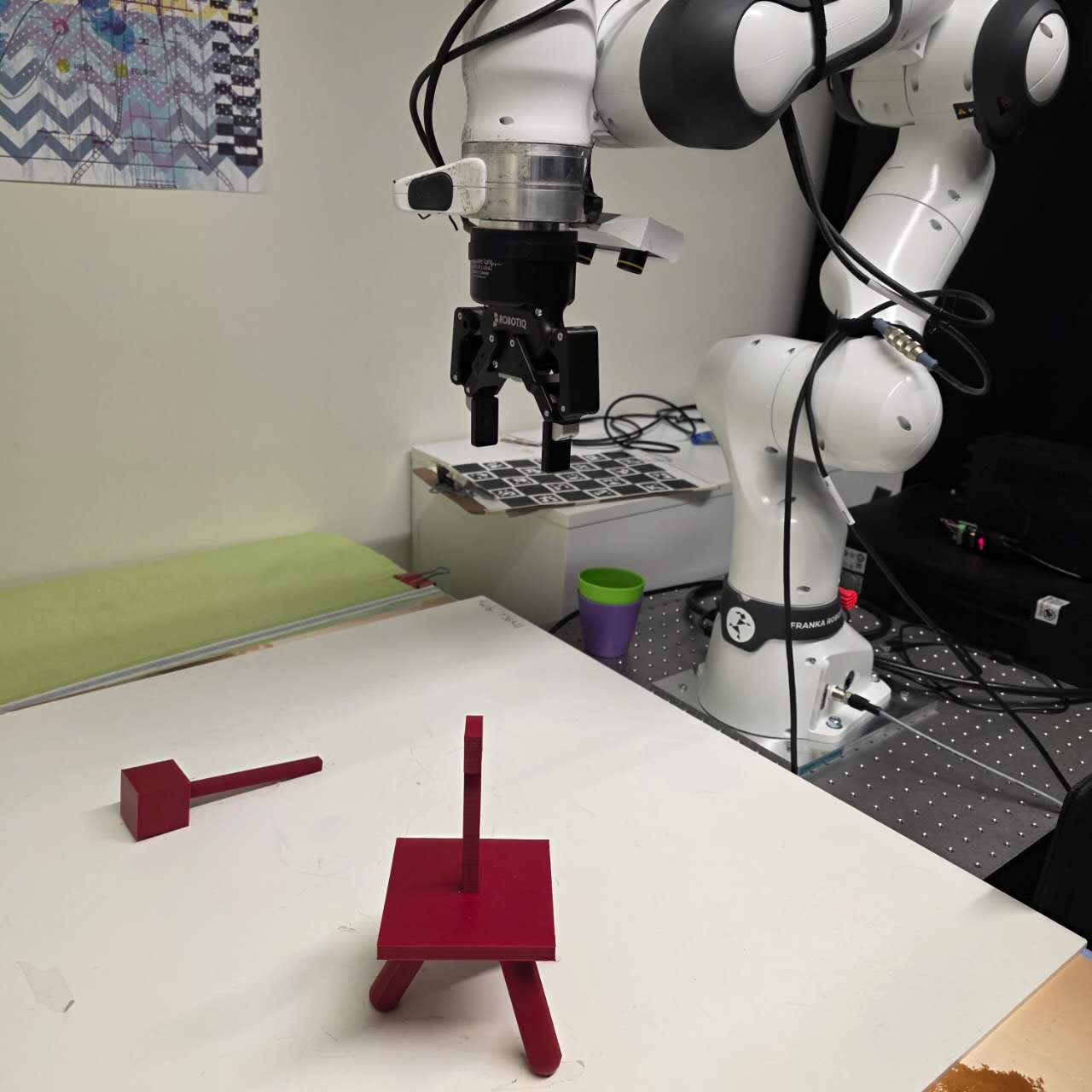}{Real: Threading}\hspace{3pt}%
\realphoto{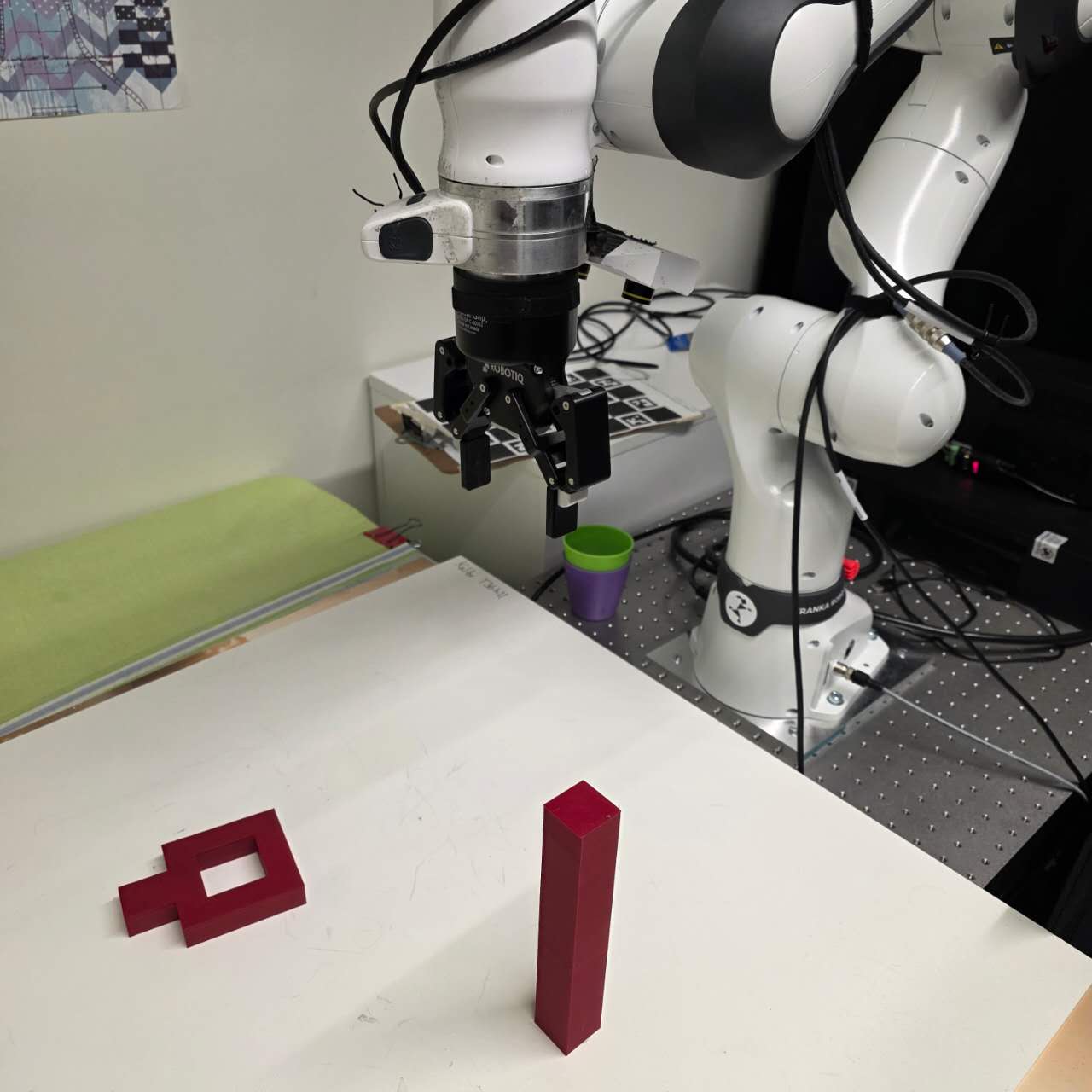}{Real: Square}\hfill
\begin{minipage}[t]{0.395\textwidth}\vspace{0pt}\centering
  \includegraphics[width=\linewidth]{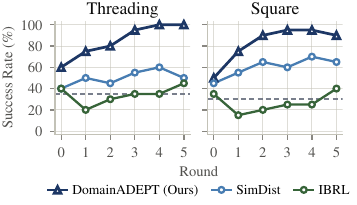}
\end{minipage}
\caption{%
  \textbf{\DomainADEPT adapts faster and reaches a higher success rate than the baselines on the real robot.}
  \emph{Left:} the simulated source domain (Threading shown) and the two real-robot tasks, all with a Robotiq gripper.
  \emph{Right:} success rate after each adaptation round. Each round adds 10 real-world episodes, and each point is evaluated over 20 trials. The grey dashed line is the zero-shot success rate of the source policy deployed on the real robot without any real-world data.
}
\label{fig:real-robot}
\end{figure*}

To answer Question (4), we use simulation as the source domain and a physical Franka Research 3 robot with a Robotiq 2F-85 gripper as the target domain, on Threading and Square. The simulation uses the same gripper and is built in MuJoCo to match the real scene in camera viewpoints, lighting, object appearance and table geometry, with randomized background, illumination and object positions, so that the remaining gap is mainly in the dynamics (Fig.~\ref{fig:real-robot}, left). Observations are RGB images from a global camera (ZED 2i) and a wrist camera (ZED Mini) together with proprioception.

In simulation, a state-based RL expert is trained and used to collect data, from which the image-based policy, critic and world model (App.~\ref{app:model}) are distilled by Eq.~\ref{eq:simdist-distill}. \DomainADEPT, SimDist and IBRL all start from these components, and \DomainADEPT differs from SimDist only in the tether and the dynamics ensemble. IBRL uses the image-based policy and critic with the prior-preference margin. Before adaptation, the policy is fine-tuned on 20 real-world demonstrations collected by a human operator, who matches the execution speed of the source expert's successful rollouts in simulation as closely as possible. Adaptation runs for five rounds: in each round the method collects 10 real-world episodes, is updated on all data collected so far, and is evaluated over 20 trials.

Fig.~\ref{fig:real-robot} shows the results. Before any real-world interaction, \DomainADEPT already succeeds in 12/20 trials on Threading and 10/20 on Square, compared with 8/20 and 9/20 for SimDist. Since no dynamics adaptation has taken place at this point, this difference comes from both the tethered proposal policy and the source-trained dynamics ensemble. As adaptation proceeds, \DomainADEPT improves steadily and reaches 20/20 on Threading and 18/20 on Square after 50 real-world episodes, with a peak of 19/20 on Square in Rounds~3 and 4. SimDist improves little over the same rounds and ends at 10/20 on Threading and 13/20 on Square, which mirrors the plateau observed in simulation. IBRL drops after the first round and only returns to roughly its initial success rate by Round~5 (9/20 and 8/20). Consistent with the cross-domain experiments in Sec.~\ref{sec:sim2sim}, these results indicate that tethering provides a better starting point and that the dynamics ensemble allows performance to keep improving as target data accumulates.

\section{Conclusion}
\label{sec:conclusion}

We show that value transfer is an important factor in comparing model-free and model-based adaptation. Our experiments highlight the complementary benefits of dynamics accuracy and prior-guided data collection, motivating \DomainADEPT: dynamics ensembles and tethered proposal fine-tuning with a frozen source value. \DomainADEPT improves adaptation under limited target interaction budgets, demonstrating the benefit of selectively adapting transferred components.

\bibliographystyle{plainnat}
\bibliography{main}

\newpage

\beginappendix

\section{Extended Related Work}
\label{app:extended-rw}

\subsection{Additional Approaches to Cross-Domain Adaptation}

System identification fits a parameterized dynamics model using target-domain observations~\citep{ramos2019bayessim, chebotar2019closing, memmel2024asid, xu2026deal}. Its effectiveness depends on the chosen parameterization: effects such as contact transients and nonlinear friction may remain difficult to capture, leaving residual errors that affect policy transfer. Other approaches adapt policies through target-domain interaction~\citep{torne2024reconciling}, jointly train on source and target-domain data~\citep{maddukuri2025sim, shi2026beyond}, or use human corrections during execution~\citep{pmlr-v270-jiang25a}. These approaches differ in how they obtain and use target-domain information. Our study focuses on adaptation with a fixed set of target demonstrations and a limited online interaction budget, investigating the contribution of world models after controlling for value transfer.

\subsection{Model Error, Ensembles, and Disagreement}
\label{app:rw-ensemble}

Many prior works have studied how to address inaccuracies in learned dynamics models by using bootstrap resampling in model ensembles to decorrelate individual models~\citep{abbeel2006using, lakshminarayanan2017simple}, while using the ensemble mean as a low-variance predictor to improve training stability~\citep{kurutach2018model}. \DomainADEPT relies on this property. In addition, some methods use the uncertainty of ensemble models as a penalty to constrain learning to regions where the model is reliable~\citep{kidambi2020morel, yu2020mopo, yu2021combo}. Other methods instead use such uncertainty as an intrinsic reward to guide exploration, encouraging more learning in regions with larger model errors to reduce their impact~\citep{pathak2019self, shyam2019model, sekar2020planning}.

We evaluate both strategies but observe no significant improvement (App.~\ref{sec:tuning}). One plausible explanation is that the tether mechanism already restricts the planner to regions covered by the source dynamics model. As a result, there is little room for pessimistic penalties to take effect, and exploration bonuses contribute little.

\section{Environment Details}

\begin{figure*}[h]
\centering
\begin{subfigure}[t]{0.19\textwidth}\centering
  \taskpanel{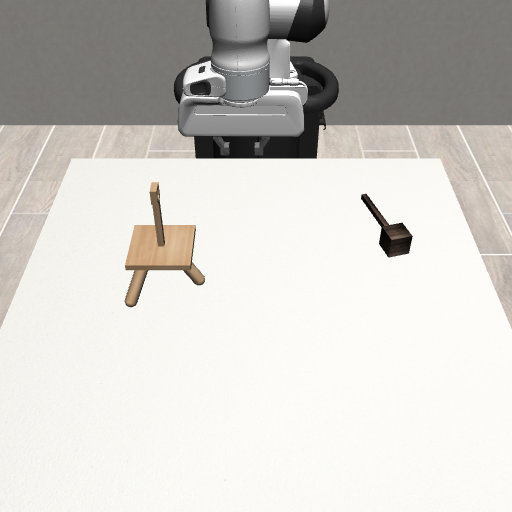}\caption{Threading}\label{fig:env-threading}
\end{subfigure}\hfill
\begin{subfigure}[t]{0.19\textwidth}\centering
  \taskpanel{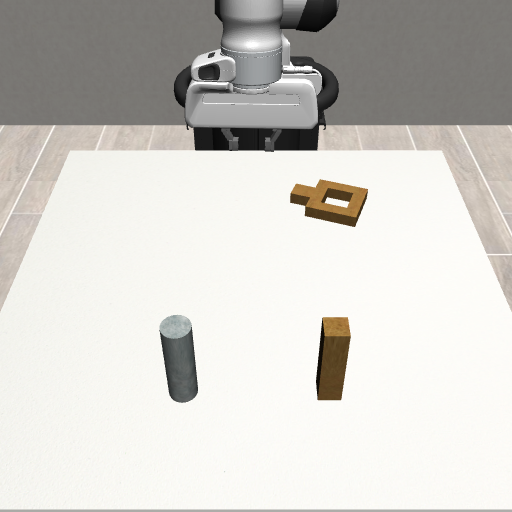}\caption{Square}\label{fig:env-square}
\end{subfigure}\hfill
\begin{subfigure}[t]{0.19\textwidth}\centering
  \taskpanel{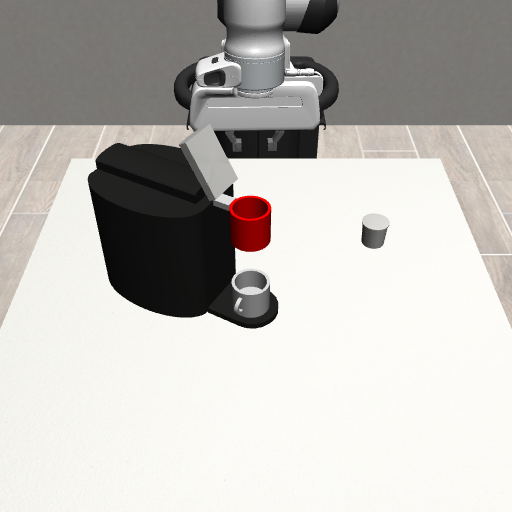}\caption{Coffee}\label{fig:env-coffee}
\end{subfigure}\hfill
\begin{subfigure}[t]{0.19\textwidth}\centering
  \taskpanel{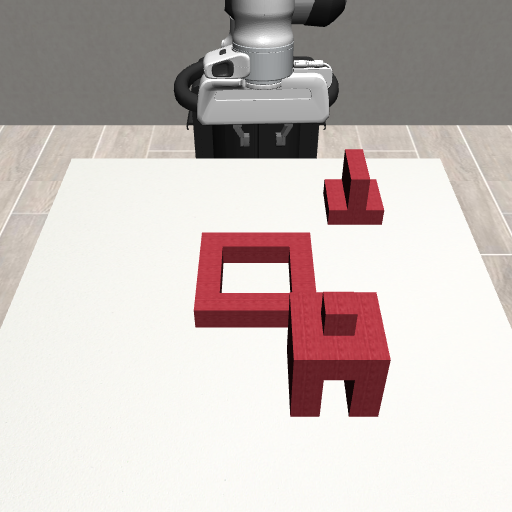}\caption{TPA}\label{fig:env-tpa}
\end{subfigure}\hfill
\begin{subfigure}[t]{0.19\textwidth}\centering
  \taskpanel{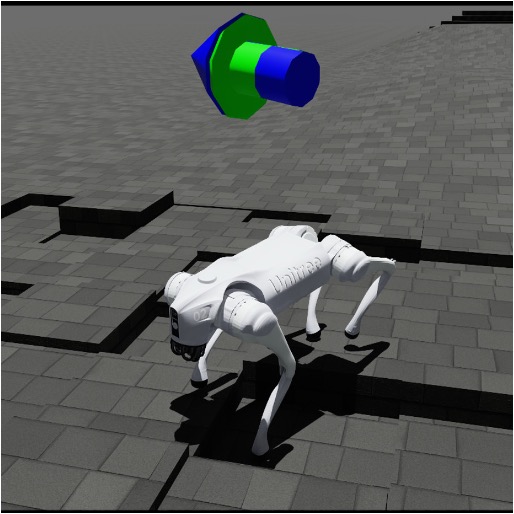}\caption{Locomotion}\label{fig:env-loco}
\end{subfigure}
\caption{%
  \textbf{The five evaluation environments.} Four contact-rich manipulation
  tasks from MimicGen and one locomotion task from IsaacLab.
}
\label{fig:envs}
\end{figure*}

We use four contact-rich manipulation tasks from MimicGen~\citep{pmlr-v229-mandlekar23a}, Threading, Square, Coffee and ThreePieceAssembly (TPA), and one locomotion task from IsaacLab~\citep{NVIDIA_Isaac_Sim}. The four manipulation tasks share one shift mechanism (multiplicative changes to physical parameters), and the locomotion task instead changes terrain geometry. All five are simulated, which allows us to run several hundred evaluation episodes per condition and, more importantly, run the same controller with the ground-truth target dynamics in place of the learned model (the oracle-dynamics experiment in Sec.~\ref{sec:planner-adapt}).

Each task gives us a source domain and a target domain. The source domain is the nominal simulator as shipped. The target domain is the same simulator with a fixed perturbation applied to its physical parameters: we scale object mass and inertia, the sliding friction of the manipulated object and of the fixture it must be inserted into, the stiffness of the gripper actuator, and the geometric clearance of the insertion. The task, the assets, the observation space and the success predicate are untouched. This is a deliberate choice: because the two domains differ only in physics, a policy that fails after transfer fails for a dynamics reason and not because it is looking at a different scene or being scored by a different rule.

Two consequences of that choice are worth stating explicitly. First, the success predicate is a fixed geometric tolerance on the object pose and is not re-derived from the perturbed model, so shrinking an insertion clearance makes the task physically harder without redefining the success condition. Second, the object's initial pose is drawn from the same distribution in both domains, so the gap is not a perception or registration problem.

Table~\ref{tab:app-targets} lists the perturbation for each manipulation task. Every entry is a multiplicative scale on the corresponding field of the MuJoCo model, so $1.0$ means unchanged. The scales are chosen per task so that the frozen source expert loses most of its success rate in the target domain, while a policy trained directly in the target domain can still solve the task. This makes the remaining gap attributable to adaptation rather than to task difficulty.

\begin{table}[h]
\centering
\caption{Target-domain physical perturbations. Values are multiplicative scales
on the nominal simulator ($1.0$ = unchanged; --- = not applicable to
that task). ``Fixture friction'' and ``insertion clearance'' refer to the part the object is inserted into: the ring for Threading, the peg for Square, the pod holder for Coffee, and the base hole for TPA. $\sigma$ is the standard
deviation of a Gaussian perturbation added to the robot's initial joint
configuration, applied identically in both domains. \textsuperscript{$\dagger$}For Square the scale is applied to the peg rather
than to the hole, so a value \emph{above} one shrinks the clearance; the effect
is the same as the sub-one scales elsewhere in that row.}
\label{tab:app-targets}
\small
\begin{tabular}{lcccc}
\toprule
 & Threading & Square & Coffee & TPA \\
\midrule
Object mass \& inertia      & $3.0$   & $1.0$     & $8.0$   & $1.0$     \\
Object friction             & $0.5$   & $1.0$    & $0.2$   & $1.0$     \\
Fixture friction            & $2.0$   & $2.0$   & $5.0$   & $2.0$   \\
Insertion clearance         & $0.85$  & $1.2$\textsuperscript{$\dagger$} & $1.0$ & $0.96$ \\
Gripper stiffness           & $0.12$  & $0.3$   & $0.3$   & $0.25$  \\
Lid hinge damping           & ---     & ---     & $5.0$   & ---     \\
\midrule
Episode length              & $400$   & $400$   & $400$   & $1000$  \\
Initial joint noise $\sigma$ & $0.1$   & $0.1$   & $0.1$   & $0$     \\
\bottomrule
\end{tabular}
\end{table}

The locomotion environment is a Unitree Go2 quadruped walking under a velocity command in IsaacLab~\citep{NVIDIA_Isaac_Sim}. The policy observes a 35-dimensional proprioceptive vector (base linear and angular velocity, projected gravity, joint positions and velocities, the previous action, and a cosine/sine gait phase) together with a 315-point height scan of the terrain under the robot, and outputs 12 joint position targets at 50~Hz. Episodes last 1000 control steps and terminate early on a base collision or on the trunk tipping past its orientation limit. Unlike the sparse rewards of the manipulation tasks, the locomotion policy is trained with a dense reward that combines velocity tracking, gait shaping, control smoothness, and survival. We report the survival rate, i.e., the fraction of evaluation episodes that reach the 1000-step limit without early termination.

The shift is geometric rather than parametric. The source domain uses flat ground, while the target domain replaces it with a field of boxes at difficulty $0.7$, where box height and spacing increase with difficulty. The robot, command distribution, observation space, reward, and contact parameters remain unchanged. What changes is the contact pattern that the gait must handle. On flat ground, foot touchdown is largely predictable from the joint state, whereas on the boxes, touchdown height varies across feet and steps and is available to the policy only through the height scan. This provides a locomotion analogue of the manipulation shifts: the task and reward remain unchanged, while performance is affected by a change in the underlying dynamics.

Target-domain demonstrations come from a PPO expert trained under domain
randomization with privileged observations (terrain friction, added base mass and actuator properties, none of which the distilled model sees). The expert still walks on the target terrain where the distilled policy falls, which is what makes it usable as a demonstrator. Each seed draws 20 expert episodes from 20 distinct box layouts; evaluation uses five further layouts, disjoint from both the demonstration layouts and the layout the online phase trains on, so nothing is scored on a layout used for fitting.

\begin{table}[h]
\centering
\caption{Locomotion source and target domains. The shift is terrain geometry. Every contact and actuator parameter is identical in the two domains. Terrain difficulty interpolates box height and spacing. Layout seeds index the procedural terrain generator: demonstrations, online training and evaluation use disjoint sets, so no reported number comes from a layout used for fitting.}
\label{tab:app-target-loco}
\small
\begin{tabular}{lcc}
\toprule
 & Source & Target \\
\midrule
Terrain                     & flat      & boxes \\
Terrain difficulty          & --     & $0.7$ \\
Foot friction               & $0.8$     & $0.8$ \\
Restitution                 & $0.05$    & $0.05$ \\
Added base mass (kg)        & $0$       & $0$ \\
\midrule
Observation (proprio.\ + height scan) & \multicolumn{2}{c}{$35 + 315$} \\
Action (joint position targets)     & \multicolumn{2}{c}{$12$} \\
Command (forward velocity, m/s)     & \multicolumn{2}{c}{$0.5$} \\
Episode length (steps)              & \multicolumn{2}{c}{$1000$} \\
Metric                              & \multicolumn{2}{c}{survival rate} \\
\bottomrule
\end{tabular}
\end{table}

\section{Method Details}

\subsection{Algorithm}
\label{app:algorithm}

\DomainADEPT runs in three stages. Stage~1 happens entirely in the source domain and is paid for once. Stages~2 and 3 are the adaptation proper and are the only parts that consume the target budget.

\paragraph{Stage 1: source-domain world model distillation.}
We first train an IBRL agent to convergence in the source domain, which gives us an expert policy $\pi_s^e$ and its critic $Q_s^e$. We then roll out that expert together with a set of weaker checkpoints $\{\pi_s^i\}^N_{i=1}$ saved along its training curve, and collect a large replay of source trajectories. We then distill this replay into a latent world model with five components: an encoder, a dynamics head, a reward head, a state-value head and a state-action value head. A policy head is trained alongside them by behavior cloning on the expert transitions. All components are trained jointly with the multi-step loss of Eq.~\ref{eq:simdist-distill}. The value targets are relabeled by the frozen source critic, so the value head learns $V^{\pi_s^e}$ rather than a return estimate from sparse rewards.

Two details are important. First, the dynamics head is an ensemble of $K$ heads that share the encoder but are independently initialized and trained on independent bootstrap subsets of each batch, so they disagree off the data manifold. Second, the gradient of the policy-cloning term is stopped before it reaches the encoder, so the policy cannot reshape the latent space that the dynamics depends on.

\paragraph{Stage 2: proposal policy warm-up on target demonstrations, tethered to the source.}
We use the $20$ target demonstrations and no target interaction. We fine-tune only the policy head, minimizing the behavior cloning loss plus the tether penalty of Eq.~\ref{eq:tether}. The encoder, the dynamics, the reward and the value heads are all frozen.

\paragraph{Stage 3: target-domain dynamics adaptation.}
We alternate collection and dynamics fitting in rounds. In each round the agent acts in the target domain with the MPPI planner for a fixed number of transitions, appends them to a replay buffer, and then takes a number of gradient steps on the dynamics heads only, using the same latent-consistency loss as Stage~1, restricted to the dynamics term. The encoder, the reward head, the value head and the policy head all stay frozen for the entire stage.

\begin{algorithm}[h]
\caption{\DomainADEPT}
\label{alg:simoaed}
\begin{algorithmic}[1]
\Require source domain $\mathcal{M}_s$, target domain $\mathcal{M}_t$,
         target demonstrations $\mathcal{D}_t$, budget $N$,
         number of dynamics heads $K$
\Statex $\#$ Stage 1: source distillation
\State train an RL expert $(\pi_s^e, Q_s^e)$ in $\mathcal{M}_s$
\State collect diverse dataset $\mathcal{D}_s^d$ with $\pi_s^e$ and weaker checkpoints $\{\pi_s^i\}_{i=1}^C$ of it
\State distill $\{E_\xi, \{\hat p_\theta^{\,i}\}_{i=1}^{K}, \hat r_\kappa, \hat V_\omega, \pi_\eta\}$
       on $\mathcal{D}_s^d$ with Eq.~\ref{eq:simdist-distill}; relabel values with $Q_s^e$
\Statex $\#$ Stage 2: proposal policy warm-up
\State fine-tune $\pi_\eta$ only, on $\mathcal{D}_t$ with the tethering on $\mathcal{D}_s^d$ (Eq.~\ref{eq:tether})
\Statex $\#$ Stage 3: dynamics adaptation
\State $\mathcal{R} \gets \mathcal{D}_t$; \; $i \gets 0$
\While{$i < N$}
  \State collect $m$ transitions in $\mathcal{M}_t$ with MPPI, ensemble-mean rollout; append to $\mathcal{R}$; \; $i \gets i + m$
  \State take $u$ gradient steps on $\{\hat p_\theta^{\,i}\}_{i=1}^{K}$ only, latent-consistency
         loss on $\mathcal{R}$ \Comment{$E_\xi, \hat r_\kappa, \hat V_\omega, \pi_\eta$ frozen}
\EndWhile
\State \Return planner using $\{E_\xi, \{\hat p_\theta^{\,i}\}_{i=1}^{K}, \hat r_\kappa, \hat V_\omega, \pi_\eta\}$
\end{algorithmic}
\end{algorithm}

\begin{algorithm}[h]
\caption{IBRL update with the prior-preference margin (Eq.~\ref{eq:ibrl} and~\ref{eq:ibrl-margin})}
\label{alg:margin}
\begin{algorithmic}[1]
\Require frozen prior $\mu$, actor $\pi_\phi$, critic $Q_\psi$, target critic $Q_{\bar\psi}$, margins $m_{\text{roll}}, m_{\text{TD}} \ge 0$
\Function{Select}{$s, Q, m$} \Comment{shared by both channels}
  \State \textbf{if} $Q(s,\pi_\phi(s)) > Q(s,\mu(s)) + m$ \textbf{then return} $\pi_\phi(s)$ \textbf{else return} $\mu(s)$
\EndFunction
\For{each environment step}
  \State $a_t \gets \Call{Select}{s_t, Q_\psi, m_{\text{roll}}}$ \Comment{channel 1: rollouts (real and imagined)}
  \State execute $a_t$, store $(s_t, a_t, r_t, s_{t+1})$ in the replay buffer
  \State sample a batch $(s, a, r, s')$
  \State $a' \gets \Call{Select}{s', Q_{\bar\psi}, m_{\text{TD}}}$ \Comment{channel 2: TD target}
  \State update $Q_\psi$ towards $y = r + \gamma\, Q_{\bar\psi}(s', a')$; update $\pi_\phi$ to maximize $Q_\psi(s, \pi_\phi(s))$
\EndFor
\end{algorithmic}
\end{algorithm}

\subsection{Model Structure}
\label{app:model}

For tasks with state-based observations, the encoder maps the raw state to a $512$-dimensional latent normalized by SimNorm~\citep{hansen2024td} (softmax over groups of $8$), which prevents magnitude drift during multi-step rollouts. The dynamics module is an ensemble of $K$ MLP heads over this shared encoder, each predicting the next SimNorm-normalized latent; planning rolls out on their mean. The reward and value heads predict distributions over $101$ bins via two-hot cross-entropy rather than scalars, and the planner uses the expected value. The policy head maps the latent to an action with the cloning gradient stopped before the encoder. A decoder trained on detached encodings inverts the encoder for reconstruction but is not used by the planner in the default configuration.

For pixel-based observations, we replace the state encoder with a visual encoder while keeping the latent space, dynamics ensemble, and reward, value, and policy heads unchanged. Each observation consists of two $224\times224$ RGB views, one third-person view and one wrist-camera view, together with the $9$-dimensional proprioceptive state. Object-state information is therefore inferred from vision. Each camera is processed by an ImageNet-pretrained ResNet-18, and the resulting visual features are concatenated with proprioception and projected into the same $512$-dimensional SimNorm latent space used in the state-based setting. We do not use an image decoder. During Stage-1 training, the cloning loss is allowed to update the encoder at the first rollout step, while later rollout steps remain stop-gradient as in the state-based setting.
We apply standard image augmentations, including random shifts, color jitter, blur, and proprioceptive noise, with augmentation parameters held fixed across each training sequence to preserve temporal consistency.

For the real-robot experiments (Sec.~\ref{sec:real}), the simulation runs at the $10$~Hz control rate of the physical system, and both cameras are rendered at their native $224\times224$ resolution. To cover the latency of the physical setup, the source data are collected with an arm command dead time sampled uniformly from $[40, 90]$~ms, and during Stage-1 training each image observation is delayed by $0$, $1$, or $2$ control steps, sampled uniformly. For each task, the source dataset contains $36$k simulated trajectories collected by the state-based RL expert. The dynamics ensemble ($K=5$) and rollout horizon ($H=5$) are the same as in the state-based setting.

\subsection{Hyperparameters}

Table~\ref{tab:app-hparams} lists the hyperparameters. They are shared across all four manipulation tasks except for the planner's search parameters. We re-tune these per task because we find that they do not transfer across tasks, or even between a learned and an oracle dynamics model; Table~\ref{tab:app-planner} reports the swept values.

\begin{table}[h]
\centering
\caption{\textbf{\DomainADEPT hyperparameters.} Braces list the values swept per task.}
\label{tab:app-hparams}
\small
\begin{tabular}{llc}
\toprule
Stage & Parameter & Value \\
\midrule
\multirow{12}{*}{1 (distillation)}
 & Latent dimension & $512$ \\
 & SimNorm group size & $8$ \\
 & MLP hidden size / layers & $512$ / $2$ \\
 & Rollout horizon $H$ & $5$ \\
 & Per-step loss discount $\delta$ & $0.5$ \\
 & Dynamics ensemble size $K$ & $5$ \\
 & Reward/value bins, range & $101$, $[-10, 10]$ \\
 & Loss weights (dyn.\ / rew.\ / val.\ / BC ) & $20$ / $0.1$ / $0.1$ / $10$ \\
 & Learning rate & $3\times10^{-4}$ \\
 & Batch size & $256$ \\
 & Gradient steps & $800$k \\
 & Source replay size & $\sim$$55$k episodes \\
\midrule
\multirow{4}{*}{2 (proposal policy warm-up)}
 & Target demonstrations $n$ & $20$ \\
 & Gradient steps & $1000$ \\
 & Learning rate, batch size & $3\times10^{-4}$, $256$ \\
 & Tether strength $\lambda$ & \{$0.1$, $0.3$, $1.0$, $3.0$, $10$\} \\
\midrule
\multirow{4}{*}{3 (dynamics adaptation)}
 & Target budget $N$ & $50/100$k transitions \\
 & Transitions per round $m$ & $1000$ \\
 & Dynamics steps per round $u$ & $1000$ \\
 & Learning rate, batch size & $3\times10^{-4}$, $256$ \\
\bottomrule
\end{tabular}
\end{table}

\begin{table}[h]
\centering
\caption{\textbf{MPPI search parameters.} The initial std and the base-policy noise std are re-tuned per task (braces list the values used); all other entries are shared across tasks.}
\label{tab:app-planner}
\small
\begin{tabular}{lc}
\toprule
Parameter & Value \\
\midrule
Candidate sequences per iteration & $350$ ($100$ from the proposal policy, $250$ random) \\
Planning horizon & $5$ \\
CEM iterations & $3$ \\
Elites & $64$ \\
Softmax temperature & $0.4$ \\
Discount & $0.99$ \\
Initial std / minimum std & \{$0.15$, $1.0$\} / $0.05$ \\
Base-policy noise std & \{$0.01$, $0.1$\} \\
\bottomrule
\end{tabular}
\end{table}

\subsection{Baseline Details}
\label{app:baselines}

\paragraph{Domain randomization.} The DR source policy is trained with physical parameters resampled every episode: friction $\times[0.7,1.3]$, object mass $\times[0.7,1.5]$, contact solref $\times[0.7,1.5]$, solimp $\times[0.85,1.15]$, arm link mass $\times[0.9,1.1]$ and joint damping $\times[0.7,1.3]$. These ranges are typical for DR but do not reach the target perturbations in Tab.~\ref{tab:app-targets}. Covering them would require knowing the shift in advance, which is the information adaptation is meant to avoid.

\paragraph{IBRL.}
IBRL is our model-free reference. Following \citet{hu2023imitation}, a behavior-cloning prior $\mu$ is obtained by fine-tuning the source expert on the target demonstrations and then frozen. An actor $\pi_\phi$ and a twin critic $Q_\psi$ are trained online with TD3-style updates, and at every step the executed action is the critic's argmax over the two candidates $\{\pi_\phi(s), \mu(s)\}$ (Eq.~\ref{eq:ibrl}). The same argmax is used inside the Bellman backup, so the prior bootstraps the value function rather than only acting. As in RLPD~\citep{ball2023efficient}, the demonstrations are kept in a frozen half of the replay buffer, so every minibatch is half demonstration data and half online data throughout training.

We report three variants, each differing from the previous one in exactly one component:
\begin{itemize}
\item \textbf{IBRL}: the original method, with the critic initialized from scratch.
\item \textbf{IBRL + source critic}: the critic is initialized from the source expert's critic $Q_s^e$ instead. 
\item \textbf{IBRL + source critic + margin}: additionally requires the learned actor to beat the prior by a margin $m$ before it is executed: 
\begin{equation}
a(s) = \begin{cases}
\pi_\phi(s) & \text{if } Q_\psi(s,\,\pi_\phi(s)) > Q_\psi(s,\,\mu(s)) + m, \\
\mu(s) & \text{otherwise}.
\end{cases}
\label{eq:ibrl-margin-app}
\end{equation}
\end{itemize}

\paragraph{Dyna-IBRL.}
The model-based counterpart to IBRL, which isolates how the world model is used. It shares the distilled world model and the frozen prior from the same warm-up as our method, and differs only in Stage~3. Instead of planning with the model at decision time, it uses the model as a data generator: each round it branches imagined rollouts from real latents, adds them to a synthetic buffer, and trains an actor and a $Q(z,a)$ head on a mixture of real and imagined transitions. Imagination is carried out entirely in latent space rather than decoding to states and re-encoding, because that round trip is not the identity and would add error~\citep{hafner2020mastering}. Concretely, from each real latent $z_t = E_\xi(s_t)$ in the replay buffer, the model branches $H$-step imagined trajectories:
\begin{equation}
\hat{z}_{t+k+1} = \hat p_\theta(\hat{z}_{t+k},\, \hat{a}_{t+k}), \quad
\hat{a}_{t+k} = a_\psi(\hat{z}_{t+k}), \quad k = 0, \ldots, H{-}1,
\label{eq:dyna-imagination}
\end{equation}
where $a_\psi$ is the IBRL argmax of Eq.~\ref{eq:ibrl-margin}. The imagined transitions are added to a synthetic buffer, and the actor and critic are trained on a mixture of real and imagined data.

\paragraph{SGFT.}
Simulation-guided fine-tuning \citep{yin2025rapidly} transfers the source value function as a dense reward instead of as a critic initialization. Because the source value already encodes the long-horizon structure of the task, the target-domain run only has to correct behavior over a short horizon. We implement the potential-based form used in the implementation of \citet{yin2025rapidly}, which makes it a simple change from Dyna-IBRL: the reward entering the critic's Bellman backup is relabeled, and the critic is reinitialized. Writing $\Phi(z)=\hat{V}_\omega(z)$ as the trained source value function, the reward is relabeled as
\begin{equation}
\tilde{r}_t \;=\; r_t \;+\; \alpha\big(\gamma\,(1-d_t)\,\Phi(z_{t+1}) \;-\; \Phi(z_t)\big),
\qquad \Phi(z) = \hat{V}_\omega(z),
\label{eq:sgft-shaping}
\end{equation}
where $\alpha$ is the shaping weight and $d_t$ is the terminal flag. Because the shaping is potential-based, the optimal target policy is unchanged~\citep{ng1999policy}. It only redistributes the sparse terminal reward across the trajectory, which a $0/1$ signal with $\gamma=0.99$ would otherwise propagate very slowly over an episode. The effect on the critic is equivalent to warm-starting it at $\alpha\hat{V}_\omega$~\citep{wiewiora2003potential}, so the Bellman target clamp must be shifted from $[0,1]$ to $[-\alpha, 1]$ to avoid truncating the shaped values.

\paragraph{RLPD.}
An off-policy method designed to learn efficiently from a mixture of offline and online data \citep{ball2023efficient}. Following the original recipe, we sample every minibatch half offline and half online, and keep all other settings the same as in IBRL. The offline buffer is the union of a large set of source rollouts and the $20$ target demonstrations, merged into a single prior dataset. This gives RLPD more offline data than any other baseline. The critic is updated on the mixed batch:
\begin{equation}
\mathcal{L}(Q) = \tfrac{1}{2}\,
\mathbb{E}_{(s,a,r,s')\sim\mathcal{D}_{\text{off}}}\!\big[(Q(s,a) - y)^2\big]
+ \tfrac{1}{2}\,
\mathbb{E}_{(s,a,r,s')\sim\mathcal{D}_{\text{on}}}\!\big[(Q(s,a) - y)^2\big],
\quad y = r + \gamma\,\bar{Q}(s',\pi(s')).
\label{eq:rlpd}
\end{equation}

\paragraph{IQL.}
An offline RL method~\citep{kostrikov2021offline} that we use as a warm start before online fine-tuning. We first run IQL offline on source rollouts plus the target demonstrations. The value function is fit by expectile regression to avoid querying out-of-distribution actions:
\begin{equation}
\mathcal{L}(V) = \mathbb{E}_{(s,a)\sim\mathcal{D}}\!\Big[
\lvert\tau - \mathbf{1}(Q(s,a) - V(s) < 0)\rvert\,
\big(Q(s,a) - V(s)\big)^2\Big],
\label{eq:iql-value}
\end{equation}
where $\tau \in (0,1)$ is the expectile. The policy is then extracted by advantage-weighted regression:
\begin{equation}
\mathcal{L}(\pi) = \mathbb{E}_{(s,a)\sim\mathcal{D}}\!\Big[
\exp\!\big(\beta\,(Q(s,a) - V(s))\big)\,
\lVert\pi(s) - a\rVert_2^2\Big].
\label{eq:iql-policy}
\end{equation}
The resulting actor and critic then initialize an online run with the same budget and environment as the other methods.

\paragraph{DARC.}
DARC~\citep{eysenbach2020off} compensates for a dynamics shift by correcting the reward of source transitions rather than by adapting a model. We implement it on top of IBRL with the source critic and the margin. During adaptation, the current policy is rolled out in the source environment in parallel with the target environment, and the transitions $(s,a,s')$ from the two domains are stored in two replay buffers. Two domain classifiers, $p(\cdot \mid s,a,s')$ and $p(\cdot \mid s,a)$, are trained to distinguish the buffers and give the reward correction
\begin{equation}
\Delta r(s,a,s') = \log\frac{p(\mathrm{tgt} \mid s,a,s')}{p(\mathrm{src} \mid s,a,s')} - \log\frac{p(\mathrm{tgt} \mid s,a)}{p(\mathrm{src} \mid s,a)}.
\label{eq:darc}
\end{equation}
The critic is updated on batches that are half target and half source data, where the rewards of source transitions are corrected as
\begin{equation}
\tilde r^{\mathrm{src}} = r + \eta\, \Delta r(s,a,s'), \qquad y = \tilde r^{\mathrm{src}} + \gamma\,(1-d)\, \bar Q(s', a'),
\end{equation}
with $d$ the terminal flag. We report $\eta \in \{0.01, 0.1\}$.

\paragraph{Latent adaptation.}
\citet{da2026latent} freeze a skill-conditioned foundation policy and adapt only its latent input. Our source agent is a single-task expert without a skill latent, so we use the closest analogue in our architecture: the latent produced by the encoder is adapted on target data while the dynamics, reward, value and policy heads stay frozen.

\begin{table}[h]
\centering
\caption{\textbf{Baseline hyperparameters.} The upper block is shared by all online methods; the lower blocks list method-specific settings. Braces \{\} denote values swept per task, with the best one used.}
\label{tab:app-baselines}
\small
\begin{tabular}{ll}
\toprule
\multicolumn{2}{l}{\emph{Shared by all baselines}} \\
\midrule
Warm-up episodes (counted against the budget) & $30$ \\
Batch size                        & $256$ \\
Learning rate                     & $3{\times}10^{-4}$ \\
Discount $\gamma$                 & $0.99$ \\
Critics (clipped double-$Q$)      & $2$ \\
Critic updates per environment step & $5$ \\
Actor update frequency            & every $2$ critic updates \\
$n$-step return                   & $3$ \\
Exploration noise std             & $0.1$ \\
Demonstration fraction per batch  & $0.5$ \\
Target-network rate $\tau$        & $0.01$ \\
\midrule
\multicolumn{2}{l}{\emph{IBRL}} \\
\midrule
Prior-preference margin $m$       & $0$ / $0.01$ (two variants) \\
\midrule
\multicolumn{2}{l}{\emph{Dyna-IBRL}} \\
\midrule
Imagined transitions per round    & $20$k \\
Imagination rollout length        & $\{1,3,5\}$ \\
Synthetic buffer size             & $100$k \\
Real fraction per batch           & $0.5$ \\
Actor updates per round           & $500$ \\
Critic updates per round          & $5000$ \\
Collection noise std              & $0.1$ \\
Target-policy smoothing std / clip & $0.1$ / $0.3$ \\
TD-target clamp                   & $[0,\,1]$ \\
\midrule
\multicolumn{2}{l}{\emph{Dyna-IBRL $+$ SGFT}} \\
\midrule
Shaping weight $\alpha$           & \{$0.5$, $1.0$, $2.0$\}  \\
TD-target clamp                   & $[-\alpha,\,1]$ \\
\midrule
\multicolumn{2}{l}{\emph{IQL} (offline warm start, then online)} \\
\midrule
Expectile $\tau_{\text{exp}}$     & $0.9$ \\
Offline critic steps              & $80$k \\
Offline actor steps               & $20$k \\
Weighting temperature $\beta$ & $3.0$ \\
\bottomrule
\end{tabular}
\end{table}

\subsection{Computational Cost}
\label{app:compute}

All cross-domain adaptation experiments are run on a workstation with four RTX Pro 6000 Blackwell GPUs (96~GB each). The control loop runs at $20$~Hz, giving a $50$~ms budget per step. \DomainADEPT's p95 latency uses about $40\%$ of this budget in both the state and pixel settings. It is about $14\times$ slower than an MLP policy in the state setting, but the absolute latency remains small relative to the control period. Table~\ref{tab:app-inference-latency} lists the measured latencies.

\begin{table}[h]
\centering
\caption{%
  \textbf{Single-step inference latency.} Timing includes copying one
  observation from CPU to GPU, computing the action, and copying the action back
  to CPU. Each planner configuration is run three times on each of two GPUs,
  for $1000$ steps per run after discarding the first $50$ warm-up steps. MPPI
  uses the paper setting: $350$ candidates, $3$ iterations, horizon $H=5$, and
  $64$ elites.}
\label{tab:app-inference-latency}
\small
\begin{tabular}{lcc}
\toprule
Method & Median (ms) & p95 (ms) \\
\midrule
\DomainADEPT, state, MPPI $K=5$ & $11.7$ & $20.2$ \\
SimDist, state, MPPI $K=1$ & $4.8$ & $9.5$ \\
Policy head only, state & $0.86$ & $1.6$ \\
\DomainADEPT, pixel ResNet-18@$224$, MPPI $K=5$ & $13.5$ & $22.3$ \\
SimDist, pixel ResNet-18@$224$, MPPI $K=1$ & $6.5$ & $11.6$ \\
Pixel policy head only & $1.8$ & $3.7$ \\
\bottomrule
\end{tabular}
\end{table}

\begin{table}[h]
\centering
\caption{%
  \textbf{Where MPPI time is spent.} Each block
  varies one parameter while holding the others at the default planner setting. Median latency is reported in milliseconds.}
\label{tab:app-mppi-breakdown}
\small
\begin{tabular}{ll}
\toprule
Sweep & Median latency (ms) \\
\midrule
Candidates: $100$, $350$, $1000$, $3000$, $10000$
  & $11.2$, $11.5$, $18.6$, $47$, $153$ \\
Iterations: $1$, $3$, $6$, $12$
  & $5.7$, $11.4$, $21.8$, $40.0$ \\
Horizon: $1$, $3$, $5$, $8$
  & $3.1$, $7.3$, $11.4$, $17.9$ \\
Dynamics heads $K$: $1$, $2$, $3$, $5$
  & $4.8$, $6.5$, $8.3$, $12.2$ \\
\bottomrule
\end{tabular}
\end{table}

The planner is cheap in width and expensive in depth. Increasing the number of candidate sequences from $100$ to $350$ is almost free at batch size $1$. In contrast, the number of MPPI iterations and the rollout horizon scale almost linearly. The ensemble size also scales nearly linearly, adding about $1.8$~ms per additional head, because our implementation evaluates the heads serially in Python. This is an implementation cost rather than an algorithmic requirement, and it could be removed by batching the heads or capturing the rollout in a CUDA graph.

\subsection{Tether Variants}
\label{app:tether}

We define the nine variants compared in Tab.~\ref{tab:ablation_table} and state the calibration protocol that makes them comparable.

Every variant is an instance of
\begin{equation}
\mathcal{L}_{\mathrm{tether}}(\eta) \;=\; \lambda\,
\mathbb{E}_{s\sim\mathcal{D}}\Big[\,
g\big(\lVert M\,(\pi_\eta(s)-\pi_{\mathrm{ref}}(s))\rVert_2\big)\Big],
\label{eq:tether-general}
\end{equation}
which has four free components: the shape $g$ of the penalty, the state distribution $\mathcal{D}$ on which proximity is measured, the metric $M$ on action space, and the reference $\pi_{\mathrm{ref}}$ the proposal policy is pulled towards. The deployed setting is $g(x)=x^2$, $\mathcal{D}=\mathcal{D}^d_s$, $M=I$ and $\pi_{\mathrm{ref}}=\pi_s$. Block~(i) of Tab.~\ref{tab:ablation_table} varies $g$ and $M$, block~(ii) varies $\mathcal{D}$, and block~(iii) varies $\pi_{\mathrm{ref}}$.

The policy head is a deterministic $\tanh$-MLP, so the only way to define a divergence between $\pi_\eta$ and $\pi_s$ is to lift both to $\mathcal{N}(\pi(s),\sigma^2 I)$ with a constant $\sigma$. Writing $d = \lVert\pi_\eta(s)-\pi_s(s)\rVert_2$, every standard divergence between two equal-covariance Gaussians is a function of $d$ alone:
\begin{equation}
\mathrm{KL} = \frac{d^2}{2\sigma^2},\quad
W_2^2 = d^2,\quad
H^2 = 1-e^{-d^2/8\sigma^2},\quad
\mathrm{TV} = 2\Phi\!\Big(\frac{d}{2\sigma}\Big)-1,\quad
\chi^2 = e^{d^2/\sigma^2}-1,
\label{eq:divergences}
\end{equation}
where $\Phi$ is the standard normal cumulative distribution function (CDF). For small updates ($d \ll \sigma$), all five agree to leading order, $\mathcal{O}(d^2/\sigma^2)$, so constant factors are absorbed by re-tuning the scalar multiplier $\lambda$. When deviations become comparable to or larger than $\sigma$, these divergences do not span arbitrary behaviors. Instead, their growth rates relative to $d^2$ partition into three qualitative regimes, and our ablation picks the canonical, numerically stable representative for each:

\paragraph{(i) Penalty shape $g(d)$ across curvature regimes.}
Let $d(s) = \lVert \pi_\eta(s)-\pi_s(s)\rVert_2$.
\begin{itemize}
\item \textbf{Quadratic / Elastic ($\mathrm{KL}$, $W_2^2$, default):} $g(x) = x^2$, yielding $\lambda\,\mathbb{E}_s[d(s)^2]$. Because $\mathrm{KL}$ and $W_2^2$ differ by only a scalar constant $1/(2\sigma^2)$, they are identical algorithms under hyperparameter tuning. We label this merged baseline squared $L_2$ / KL. Every state exerts a restoring force proportional to its drift.
\item \textbf{Sub-quadratic / Saturating ($H^2$, $\mathrm{TV}$):} $g(x) = 1 - e^{-x^2/\tau}$, exactly matching $H^2$ ($\tau = 8\sigma^2$). Both $H^2$ and $\mathrm{TV}$ plateau at an upper bound of $1$, effectively releasing far-drifted outlier states. We use the smooth $H^2$; $\mathrm{TV}$ is a monotonic reparametrization of the same quantity and would give redundant behavior.
\item \textbf{Super-quadratic / Threshold ($\chi^2$, Trust region):} $g(x) = \mathrm{relu}(x - \epsilon)^2$. While $\chi^2$ represents the super-quadratic class, its exponential term $e^{d^2/\sigma^2}$ produces unbounded gradients that cause numerical instability, conflating optimization failure with penalty shape. We instead instantiate this regime via a hinge trust region ($\epsilon = \sigma\sqrt{2\delta}$), cleanly capturing the TRPO~\citep{schulman2015trust} principle of ``zero penalty within a safety margin, quadratic penalty beyond it'' with well-behaved curvature.
\end{itemize}
\paragraph{(ii) Underlying metric $M$.}
\begin{itemize}
\item \textbf{Function-space Fisher metric (default):} For fixed $\sigma$, the Fisher information is $F = G/\sigma^2$, where $G$ is the Gauss--Newton matrix of policy outputs. This penalizes only changes along directions that alter the output action distribution~\citep{hinton2015distilling, li2017learning}.
\item \textbf{Parameter-space $L_2$:} $c\,\lVert\eta - \eta_s\rVert_2^2$, where $\eta_s$ denotes the parameters of $\pi_s$. This replaces $F$ with the isotropic identity metric $I$. Because policy representations contain substantial null spaces that do not affect output actions, an unweighted parameter penalty uniformly penalizes all directions, incurring substantial cloning overhead for the same behavioral proximity~\citep{kirkpatrick2017overcoming}.
\item \textbf{Weight decay:} Standard Adam weight decay on the policy head shrinks weights toward $\eta = 0$ rather than $\eta_s$. This isolates generic capacity control from explicit behavioral anchoring.
\end{itemize}

\paragraph{(iii) The state distribution $\mathcal{D}$.}
The deployed setting applies the tether on all states in $\mathcal{D}^d_s$, matching the training distribution of the world model. The variant restricts the tether to the expert-and-success subset $\mathcal{D}^e_s$ on which $\pi_s$ is cloned, testing whether regularization must cover the full dynamics support or only the task manifold.

\paragraph{(iv) The reference target $\pi_{\mathrm{ref}}$.}
The deployed setting pulls towards the frozen policy $\pi_s(s)$ evaluated at $s$. The variants replace $\pi_s(s)$ with the actions recorded in the dataset, over either all of $\mathcal{D}^d_s$ or the expert-and-success subset $\mathcal{D}^e_s$. This tests whether interactive query access to $\pi_s$ is necessary or if offline dataset labels suffice.

To compare the variants fairly, we calibrate $\lambda$ so that each variant has comparable strength.
Before adaptation, we train the policy with each variant and sweep its $\lambda$ until it matches the default setting (squared $L_2$ / KL, $\lambda=1$) on
\begin{equation}
D_{\mathrm{src}} \;=\; \frac{1}{d_a}\,
\mathbb{E}_{s\sim\mathcal{D}^d_s}\big\lVert
\pi_\eta(s)-\pi_s(s)\big\rVert_1 ,
\label{eq:dsrc}
\end{equation}
with $d_a$ the action dimension. We run adaptation only when $D_{\mathrm{src}}$ approximately matches the default value of $0.025$. The resulting coefficients span a wide range (Tab.~\ref{tab:ablation_table}). Weight decay and the unfiltered recorded actions cannot reach the working point at any strength and are reported at their attainable floor.

\section{Supplementary Experiments}

\subsection{Failed Attempts}
\label{sec:failures}

\begin{figure}[t]
\centering
\begin{minipage}[t]{0.635\linewidth}
  \captionsetup{type=figure}
  \centering
  \includegraphics[width=\linewidth]{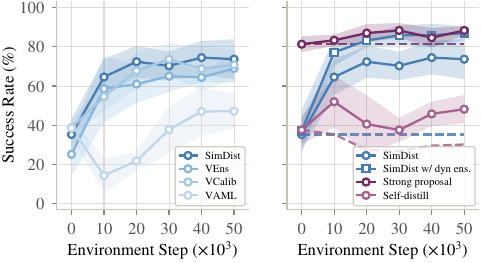}
  \caption{%
    \textbf{Additional attempts at improving value estimation and the proposal policy.} Left: SimDist compared with value-aware model learning (VAML), a pessimistic value ensemble (VEns), and value calibration (VCalib). Right: proposal self-distillation and a stronger proposal trained on 500 target demonstrations, compared with SimDist with and without a dynamics ensemble using 20 demonstrations. Solid curves show planner success; dashed curves show proposal-only success.
  }
  \label{fig:planner-negres}
\end{minipage}\hfill
\begin{minipage}[t]{0.34\linewidth}
  \captionsetup{type=figure}
  \centering
  \includegraphics[width=\linewidth]{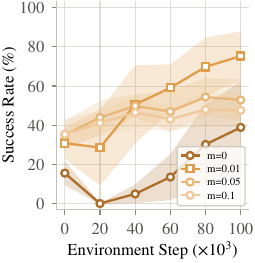}
  \caption{%
    \textbf{Margin sweep in Dyna-IBRL.} We compare Dyna-IBRL with prior-preference margins $m \in \{0, 0.01, 0.05, 0.1\}$ over 100k target interactions. The margin sets how much the learned actor must outperform the prior before it is selected over the prior.
  }
  \label{fig:margin-sweep}
\end{minipage}
\end{figure}

In addition to dynamics ensembles and policy tethering, we explore several other ways to improve SimDist. Since planning in the sparse-reward setting relies primarily on the value function for decision making, an alternative to reducing dynamics-model error is to directly reduce value-estimation error, so that the value function can make more accurate predictions on imagined latent features produced by imperfect rollouts.

Specifically, we investigate: (i) adapting the dynamics model through value estimation, namely Value-Aware Model Learning (VAML); (ii) penalizing value uncertainty using a pessimistic value ensemble; and (iii) reducing value-estimation error on imagined latent features through value calibration in imagined states. We also explore several improvements to the policy: (iv) training the proposal policy to imitate successful MPPI trajectories, thereby further improving proposal quality (Self-distill); and (v) fine-tuning the proposal policy with additional demonstrations before adaptation (Strong proposal).

None of these attempts improves adaptation (Fig.~\ref{fig:planner-negres}), which suggests that the main performance bottleneck of model-based planning lies in the accuracy of the learned dynamics model, rather than in value estimation or candidate-action generation.

\paragraph{(i) Value-aware model learning (VAML).}
Since the planner only reads the dynamics through $\hat V_\omega$, errors of $\hat p_\theta$ that leave the value unchanged are harmless to the ranking. Value-aware model learning~\citep{farahmand2017value, farahmand2018iterative, voelcker2025calibrated} therefore penalizes only the part of the model error that the value can see. We replace the dynamics training loss with
\begin{equation}
\mathcal{L}_{\text{VAML}}(\hat p_\theta) \;=\; \mathbb{E}_{\mathcal{R}}
\Big[\tfrac{1}{\sum_k \delta^k}\sum_{k=0}^{H-1} \delta^{k}\,
\big(\hat V_\omega(\hat z_{t+k+1}) - \mathrm{sg}\,\hat V_\omega\big(E_\xi(s_{t+k+1})\big)\big)^2\Big],
\end{equation}
with $\hat V_\omega$ frozen, so gradients reach $\hat p_\theta$ only through the value. Although VAML reduces value-estimation error, it increases the distance between the terminal latent state imagined by the model $\hat z_{t+H}$ and the terminal latent state obtained from actual environment rollouts $z_{t+H}$. This ultimately degrades the latent geometry on which planning relies to rank trajectories according to their value estimates.

\paragraph{(ii) Value ensemble with pessimism (VEns).}
Following MRS.Q~\citep{chang2026surprising}, we replace the value head by an ensemble of $N_V=10$ heads, each trained on an independent Bernoulli($0.5$) mask $m_i$ of every batch and with a frozen random prior function $\tilde g_i$ of scale $\beta=3$ to keep the members diverse:
\begin{equation}
\hat V_i(z) \;=\; g_i(z) + \beta\, \tilde g_i(z), \qquad
\mathcal{L}_{V} \;=\; \tfrac{1}{N_V}\sum_{i=1}^{N_V}
\mathbb{E}\big[m_i\, \ell\big(\hat V_i(z_{t}),\, Q^e_s(s_t, \pi^e_s(s_t))\big)\big],
\end{equation}
and the planner scores the terminal state pessimistically with
$\hat V_{\min}(z) = \min_{i} \hat V_i(z)$ in place of $\hat V_\omega$. However, pessimism is effective only when the ensemble members disagree in their value estimates. In our setting, target-domain states remain within the support of the source data. The level of disagreement on states from target-domain trajectories is nearly identical to that on corresponding states from the source domain ($0.0083$ vs. $0.0078$), so the pessimism penalty has little to act on during adaptation.

\paragraph{(iii) Reducing the value error at the imagined state (VCalib).}
The planner evaluates $\hat V_\omega$ at the imagined latent $\hat z_{t+H}$, not at the true one $z_{t+H}$, so its effective value error is $\varepsilon(s_t, a_{t:t+H}) = \hat V_\omega(\hat z_{t+H}) - \hat V_\omega(z_{t+H})$. In the oracle dynamics experiment, feeding the real $z_{t+H}$ to the same value head solves the task. Therefore, it is natural to calibrate the value to the imagined latent and remove $\varepsilon$. Each round, after the dynamics update, we regress the value head on real target segments from $\mathcal{R}$:
\begin{equation}
\min_{\hat V_\omega}\;
\mathbb{E}_{(s_t,\,a_{t:t+H},\,s_{t+H})\sim\mathcal{R}}
\Big[\ell\Big(\hat V_\omega\big(\hat p^{H}_\theta(E_\xi(s_t), a_{t:t+H})\big),\;
\hat V^{0}_\omega\big(E_\xi(s_{t+H})\big)\Big)\Big],
\end{equation}
where $\hat p^H_\theta$ is the $H$-step latent rollout (no gradient) and $\hat V^0_\omega$ is a frozen copy of the source value head. The imagined-state error does go down, but the planner does not improve. This is because MPPI ranks candidates by their values, so what matters is the relative value error across candidate trajectories. Value calibration reduces the absolute value error, but not the relative error between candidate trajectories.

\paragraph{(iv) Self-distilling the planner into the proposal policy (Self-distill).}
The planner is a policy-improvement operator on top of $\pi_\eta$, so its successful rollouts could serve as new demonstrations. Let $\mathcal{R}^{+}\subset\mathcal{R}$ be the transitions of successful target episodes, whose actions are the MPPI outputs. After the first $5$k transitions, each round trains on
\begin{equation}
\min_{\pi_\eta}\;
\tfrac12\,\mathbb{E}_{(s,a)\sim\mathcal{D}_t}\big\Vert \pi_\eta(\mathrm{sg}(z)) - a\big\Vert_2^2
\;+\; \tfrac12\,\mathbb{E}_{(s,a)\sim\mathcal{R}^{+}}\big\Vert \pi_\eta(\mathrm{sg}(z)) - a\big\Vert_2^2 ,
\end{equation}
where half of each batch drawn from $\mathcal{D}_t$ keeps the proposal policy from collapsing onto a few rollouts. The loop only clones successes, which already come from where the planner works well. However, this self-distillation strategy does not effectively improve the proposal policy. The dashed curve in the right panel of Fig.~\ref{fig:planner-negres} shows that the degraded performance of the proposal policy itself also negatively affects MPPI. To investigate whether a sufficiently strong proposal policy can improve adaptation, we conduct experiment (v).

\paragraph{(v) More target demonstrations for the proposal policy (Strong proposal).}
If the proposal policy were the bottleneck, a stronger proposal policy should improve the planner. We keep all other settings fixed and increase the target demonstration set from $20$ to $500$ episodes:
\begin{equation}
\min_{\pi_\eta}\;
\mathbb{E}_{(s,a)\sim\mathcal{D}_t^{(500)}}
\big\Vert \pi_\eta\big(\mathrm{sg}(E_\xi(s))\big) - a \big\Vert_2^2
\qquad\text{instead of}\qquad \mathcal{D}_t^{(20)}.
\end{equation}
The number of BC steps is raised from $1$k to $8$k so that the larger set is actually fitted. The dark red dashed line in Fig.~\ref{fig:planner-negres} shows that the proposal policy does become stronger. Even so, SimDist with a dynamics ensemble matches its performance after adaptation with only 30k transitions. The former uses only 20 demonstrations and improves the proposal policy from an initial success rate of 38\% to 85\% through MPPI, while the latter improves an already strong proposal policy from 80\% to only 85\%. This suggests that fully realizing the potential of model-based planning depends not on how strong the proposal policy is, but on the accuracy of the dynamics model.

\subsection{Sweep Experiments}
\label{sec:tuning}

\paragraph{Margin.} After sweeping $m$, we find that $m=0.01$ works best for Dyna-IBRL adaptation, as it uses the prior effectively during warm-up. As shown in Fig.~\ref{fig:margin-sweep}, when $m$ is small (e.g., $m=0$), the actor wins the argmax immediately, before the critic can meaningfully rank either candidate, and the policy needs a larger budget to improve. When $m$ is large (e.g., $m=0.1$), the actor never wins the argmax at any logging point, so the prior acts in every episode and performance improves slowly.

\begin{figure*}[t]
\centering
\includegraphics[width=\linewidth]{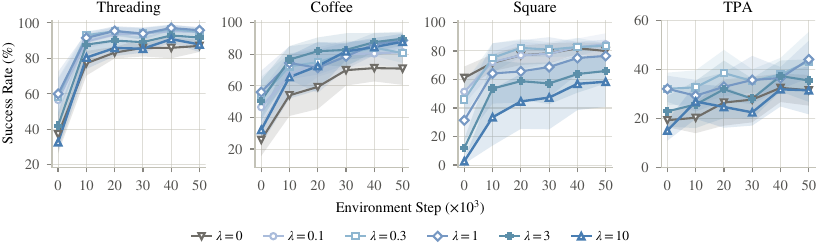}
\caption{%
  \textbf{Tether strength $\lambda$ on four manipulation tasks.} We sweep $\lambda \in \{0, 0.1, 0.3, 1, 3, 10\}$ during proposal warm-up on Threading, Coffee, Square, and TPA, then evaluate adaptation over 50k target interactions.
  Larger $\lambda$ penalizes deviations from the source policy more strongly.
}
\label{fig:tether-lambda}
\end{figure*}

\paragraph{Tether strength.} We sweep $\lambda \in \{0, 0.1, 0.3, 1, 3, 10\}$ on four tasks and report the best-performing setting for each task in Fig.~\ref{fig:main-sim2sim}. As shown in Fig.~\ref{fig:tether-lambda}, the optimal $\lambda$ varies across tasks, with the best values mostly between $0.1$ and $1$, suggesting that when target-domain demonstrations are limited, a relatively weak tether often performs better.
The sweep also shows a clear trade-off: a tether that is too weak, or no tether at all, performs worse, while a tether that is too strong, or no fine-tuning on target-domain demonstrations at all, is also inferior to choosing an appropriate tether strength.

\begin{figure*}[t]
\centering
\includegraphics[width=0.8\linewidth]{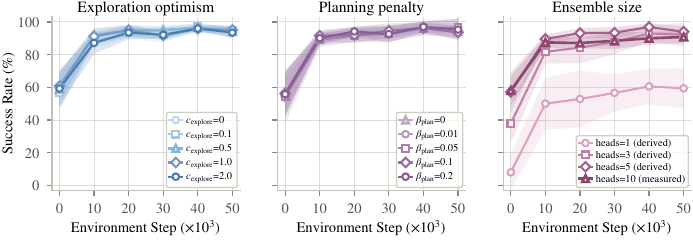}
\caption{%
  \textbf{Dynamics ensemble hyperparameters.} On Threading, we vary the exploration bonus coefficient
  $c_{\mathrm{explore}}$ (left), the planning penalty coefficient
  $\beta_{\mathrm{plan}}$ (middle), and the number of dynamics heads
  (right).
  The first two use ensemble disagreement to encourage exploration
  or penalize uncertain plans, respectively.
  All panels report success over 50k target interactions.
}
\label{fig:ensemble-sweeps}
\end{figure*}

\paragraph{Exploration optimism, planning penalty, and number of dynamics heads.} We test whether dynamics ensemble disagreement can guide exploration or improve planning. Let $J(\mathbf a)$ denote the original planner score for a candidate action sequence $\mathbf a$, and let $U(\mathbf a) = \sum_{k=0}^{H-1} u(\hat z_k, a_k)$ denote its dynamics ensemble disagreement accumulated along the rollout, where
\begin{equation}
u(z,a) = \frac{1}{K}\sum_{i=1}^{K} \frac{1}{d}\,\big\lVert \hat p_\theta^{\,i}(z,a) - \bar p_\theta(z,a) \big\rVert_2^2
\label{eq:disagreement}
\end{equation}
is the per-step disagreement between the $K$ heads and $d$ is the latent dimension. Optimistic exploration rewards uncertain trajectories, while pessimistic planning penalizes them:
\begin{equation}
  J_{\mathrm{explore}}(\mathbf a) = J(\mathbf a) + c_{\mathrm{explore}} U(\mathbf a),
  \qquad
  J_{\mathrm{plan}}(\mathbf a) = J(\mathbf a) - \beta_{\mathrm{plan}} U(\mathbf a).
\end{equation}
The exploration bonus is used during target-data collection, while the planning penalty is applied when scoring candidate trajectories. Fig.~\ref{fig:ensemble-sweeps} compares these choices on Threading. Neither provides a clear improvement over setting its coefficient to zero. Increasing the ensemble size from one to five heads improves success, while ten heads provide no further gain. We therefore use five dynamics heads without exploration bonuses or planning penalties.

\paragraph{Ensemble mean under contact.}
\label{app:ensemble-contact}
Planning on the ensemble mean could be harmful if the heads predict different contact outcomes, since the mean would then fall between modes and be less accurate than a single head. We test this on Threading by rolling out adapted checkpoints (3 seeds, 30 episodes each) and splitting every executed step by contact phase: free motion, gripper--needle contact, and needle--ring contact. For each phase we measure the per-step disagreement $u$ defined above and compare the 5-step prediction error of the ensemble mean with that of the best single head chosen in hindsight. Tab.~\ref{tab:ensemble-contact} shows no sign of multimodal predictions. Disagreement in the two contact phases is comparable to that in free motion, and the error of the hindsight-best head is $13$--$36\%$ higher than that of the ensemble mean in every seed and phase.

\begin{table}[h]
\centering
\caption{\textbf{Ensemble predictions by contact phase on Threading.} Disagreement $u$ and the 5-step prediction errors are averaged over the executed steps in each phase. ``Best head'' is the single head with the lowest error, chosen in hindsight. A ratio above one means the ensemble mean is more accurate.}
\label{tab:ensemble-contact}
\small
\begin{tabular}{clcccc}
\toprule
 & & Disagreement $u$ & \multicolumn{2}{c}{5-step error ($\times 10^{-2}$)} & Best head \\
\cmidrule(lr){4-5}
Seed & Contact phase & ($\times 10^{-3}$) & Ensemble mean & Best head & / mean \\
\midrule
\multirow{3}{*}{1} & Free motion & $1.6$ & $4.47$ & $5.75$ & $1.28$ \\
 & gripper--needle & $1.8$ & $7.81$ & $9.84$ & $1.26$ \\
 & needle--ring & $1.7$ & $7.33$ & $9.40$ & $1.28$ \\
\midrule
\multirow{3}{*}{2} & Free motion & $2.3$ & $11.19$ & $15.24$ & $1.36$ \\
 & gripper--needle & $1.6$ & $5.51$ & $6.40$ & $1.16$ \\
 & needle--ring & $1.3$ & $3.68$ & $4.16$ & $1.13$ \\
\midrule
\multirow{3}{*}{3} & Free motion & $1.6$ & $5.17$ & $6.92$ & $1.34$ \\
 & gripper--needle & $1.5$ & $4.60$ & $5.61$ & $1.22$ \\
 & needle--ring & $1.7$ & $8.80$ & $10.60$ & $1.20$ \\
\bottomrule
\end{tabular}
\end{table}

\subsection{Dynamics Ensembles and Candidate Selection}
\label{app:ensemble-ranking}

We evaluate whether dynamics ensembles improve candidate selection in the target domain. We consider candidate action sequences near the proposal policy and compare their scores after model rollouts with their scores after true environment rollouts. Each model uses its own value head for both scores:
\begin{equation}
\hat v_i = \hat V(\hat z_H^{\,i}), \qquad
v_i = \hat V(E(s_H^{\,i})),
\end{equation}
where $\hat z_H^{\,i}$ is the imagined terminal latent and $s_H^{\,i}$ is the true terminal state for candidate $i$. We report the Spearman rank correlation $\rho$ between $\{\hat v_i\}$ and $\{v_i\}$, and normalized selection regret:
\begin{equation}
\frac{\mathrm{regret}}{\sigma}
= \frac{\max_i v_i-v_{\hat i}}{\operatorname{Std}_i(v_i)},
\qquad \hat i=\arg\max_i \hat v_i.
\end{equation}
Higher correlation and lower regret indicate better candidate selection. The reference scores $v_i$ are value estimates at true terminal states, not observed returns. These metrics measure how model rollouts affect candidate scores, not the accuracy of the value head itself.

\begin{table}[t]
\centering
\caption{\textbf{Candidate selection with adapted dynamics models.}
Ranking metrics use target-domain candidates near the proposal policy.
The variants use one, three or five heads from the adapted checkpoints, with everything else unchanged.}
\label{tab:ensemble-ranking}
\begin{tabular}{ccc}
\toprule
Dynamics heads & Rank $\rho \uparrow$ & Regret$/\sigma \downarrow$ \\
\midrule
1 & 0.532 & 0.811 \\
3 & 0.566 & 0.724 \\
5 & 0.595 & 0.706 \\
\bottomrule
\end{tabular}
\end{table}

As shown in Tab.~\ref{tab:ensemble-ranking}, going from one to three to five heads progressively improves both rank correlation and regret, with smaller gains from three to five heads. This supports averaging multiple dynamics predictions to improve candidate selection. We limit the conclusion to candidates near the proposal policy. The ensemble still has substantial selection error, and these results do not imply oracle-level predictions. 

\subsection{Controlling for Encoder Transfer}
\label{app:encoder-control}

Sec.~\ref{sec:mf-vs-mb} gives IBRL the source critic, but the model-based pipeline carries two further pieces of source knowledge: an encoder that is frozen during adaptation, and heads trained on value targets relabeled by $Q_s^e$ (Eq.~\ref{eq:simdist-distill}). We test whether these account for the remaining advantage of Dyna-IBRL by also giving IBRL a source-pretrained encoder that is kept frozen during adaptation. All variants use the source critic and the prior-preference margin, so they are directly comparable to MF-3. \emph{(i) Model-based encoder:} IBRL is trained on the representation of the world-model encoder $E_\xi$ and is initialized from the world-model policy head $\pi_\eta$ and Q-value head $\hat q_\psi$, i.e., the same components that Dyna-IBRL and SimDist start from. \emph{(ii) Shared encoder:} the actor and critic are trained in the source domain with one encoder learned from the actor and critic losses. \emph{(iii) Separate encoders:} the actor and critic are trained in the source domain with one encoder each.

\begin{wrapfigure}[18]{r}{0.36\textwidth}
\centering
\includegraphics[width=\linewidth]{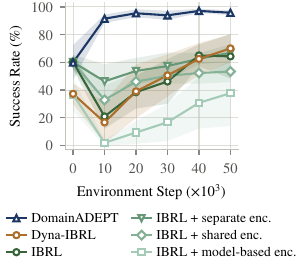}
\caption{%
  \textbf{Transferring a source-pretrained encoder to IBRL on Threading.} IBRL is MF-3 and Dyna-IBRL is DY-4 from Tab.~\ref{tab:mf-vs-mb-budget}. Shading is $\pm 1$ standard deviation across 10 seeds.}
\label{fig:encoder-ibrl}
\vspace{-1em}
\end{wrapfigure}

Fig.~\ref{fig:encoder-ibrl} shows the results on Threading. The RL-trained encoders reduce the drop that IBRL suffers at the start of adaptation, but they do not raise success at the 50k budget. Initializing IBRL from the world-model components performs worst. A possible reason is that the world-model Q head distills the source critic only on the actions in the world-model training data. Its ranking of actions outside this distribution is therefore unconstrained, which makes it less reliable than the original source critic for IBRL's action selection. In all three cases the final success stays below Dyna-IBRL, so encoder transfer does not explain the advantage of Dyna-style adaptation at the matched budget.

\subsection{Adaptation under Larger Dynamics Shifts}
\label{app:shift-ladder}

The experiments in the main text use one target configuration per task. Here we vary the size and the type of the shift on Threading to test whether the frozen source value remains sufficient, whether \DomainADEPT keeps its advantage, and whether tethering prevents the behavior change that larger shifts require.

\paragraph{Shift configurations.}
Tab.~\ref{tab:shift-configs} lists a ladder of five configurations of increasing difficulty. Level~1 is the configuration used in the main text. Level~4 additionally moves the needle's center of mass towards its tip. We also consider three shifts of a different type while keeping the Level~1 parameters. Gripper delay delays every gripper command by 15 control steps. Hole rotation rotates the hole by $45^\circ$, so the needle must be rotated before it can be inserted. Action-frame rotation rotates the frame in which actions are executed by $45^\circ$, so every source action is systematically wrong.

\begin{table}[h]
\centering
\caption{\textbf{Shift configurations on Threading.} Entries are multiplicative scales on the nominal simulator as in Tab.~\ref{tab:app-targets}, except for the CoM offset and the gripper delay. Level~1 is the configuration used in the main text.}
\label{tab:shift-configs}
\small
\begin{tabular}{lccccccc}
\toprule
 & Object & Object & Fixture & Insertion & Gripper & CoM & Gripper \\
Configuration & mass & friction & friction & clearance & stiffness & offset & delay \\
\midrule
Level 0 & $1.7$ & $0.7$ & $1.4$ & $0.92$ & $0.35$ & \na & \na \\
Level 1 (main text) & $3.0$ & $0.5$ & $2.0$ & $0.85$ & $0.12$ & \na & \na \\
Level 2 & $5.0$ & $0.3$ & $3.0$ & $0.85$ & $0.08$ & \na & \na \\
Level 3 & $8.0$ & $0.3$ & $3.0$ & $0.85$ & $0.05$ & \na & \na \\
Level 4 & $8.0$ & $0.3$ & $3.0$ & $0.82$ & $0.05$ & $-0.12$\,cm & \na \\
Gripper delay & $3.0$ & $0.5$ & $2.0$ & $0.85$ & $0.12$ & \na & 15 steps \\
\bottomrule
\end{tabular}
\end{table}

\paragraph{Is the source value still sufficient?}
We repeat the oracle experiment of Fig.~\ref{fig:oracle-dyn-diag}, in which MPPI plans with the target simulator as its dynamics model and with the frozen source value. The first two columns of Tab.~\ref{tab:shift-results} show that the source value remains effective from Level~0 to Level~3 and under the gripper delay (success $\ge 0.88$), although the source policy alone drops from $0.65$ to $0$. These shifts change how states are reached but not which states are good. MPPI uses the value only to rank candidate states, so the source value stays useful as long as this ranking is preserved.

The source value degrades once the shift changes which states are good. At Level~4 the shifted center of mass puts the in-hand needle pose outside the support of the source data, successful grasps require a higher gripper position, and oracle success falls to $0.76$. Under the hole rotation, states that lead to success in the source domain no longer do so, and oracle success is $0$. In this case the value must be relearned in the target domain, which is outside what \DomainADEPT does.

\begin{table}[h]
\centering
\caption{\textbf{Results under each shift configuration on Threading.} \textit{Oracle MPPI}: MPPI with the target simulator as dynamics and the frozen source value (100 episodes). \textit{Source policy}: the source policy without adaptation. The last three columns report success after 50k target transitions (10 seeds), with $\lambda = 1$ for \DomainADEPT in every configuration. IBRL uses the source critic and the margin (MF-3).}
\label{tab:shift-results}
\small
\begin{tabular}{lccccc}
\toprule
 & \multicolumn{2}{c}{Without adaptation} & \multicolumn{3}{c}{After 50k target transitions} \\
\cmidrule(lr){2-3}\cmidrule(lr){4-6}
Configuration & Oracle MPPI & Source policy & \DomainADEPT & SimDist & IBRL \\
\midrule
Level 0 & 1.00 & 0.65 & \textbf{0.974} & 0.785 & 0.685 \\
Level 1 (main text) & 1.00 & 0.11 & \textbf{0.958} & 0.760 & 0.670 \\
Level 2 & 0.98 & 0.01 & \textbf{0.655} & 0.291 & 0.057 \\
Level 3 & 0.88 & 0.00 & \textbf{0.187} & 0.057 & 0.011 \\
Level 4 & 0.76 & 0.00 & \textbf{0.180} & 0.049 & 0.007 \\
Gripper delay & 0.96 & 0.02 & \textbf{0.682} & 0.317 & 0.134 \\
Hole rotation & 0.00 & 0.00 & \na & \na & \na \\
\bottomrule
\end{tabular}
\end{table}

\paragraph{Adaptation performance.}
The last three columns of Tab.~\ref{tab:shift-results} compare \DomainADEPT with SimDist and IBRL after 50k target transitions, using a single tether strength $\lambda = 1$ for every configuration. \DomainADEPT has the highest success in all six configurations. Absolute performance falls as the shift grows, and at Levels~3 and 4 all methods are far below the oracle. Since the oracle differs from \DomainADEPT only in its dynamics model, this gap is due to the dynamics error that remains after 50k transitions and not to the frozen value, in line with Sec.~\ref{sec:planner-adapt}.

\paragraph{Does tethering prevent new behavior?}
Tethering keeps the proposal policy close to the source policy, which could be harmful when the target domain requires different actions. We vary $\lambda$ on three shifts where the source policy fails: Level~3 and gripper delay, where the source value remains effective, and the action-frame rotation, where the source actions are systematically wrong. Tab.~\ref{tab:tether-shift} shows that tethering helps in the first two cases. Without the tether, fitting 20 demonstrations moves the proposal policy into regions where the dynamics and the source value are inaccurate, and the success of MPPI before any adaptation drops from $0.15$ to $0.05$ at Level~3 and from $0.54$ to $0.09$ under the gripper delay. The tether acts only on this warm-up stage. During adaptation, MPPI searches a much wider region than the proposals, so the executed behavior can still move away from the source policy.

When the source actions are systematically wrong, a strong tether does hurt: under the action-frame rotation, $\lambda = 3$ is below both $\lambda = 0$ and $\lambda = 1$. A moderate tether ($\lambda = 1$) is the best or close to the best setting in all three shifts, so we recommend it as the default when the shift is unknown.

\begin{table}[h]
\centering
\caption{\textbf{Tether strength under shifts that require new behavior.} Success after 50k target transitions on Threading (10 seeds, 300 evaluation episodes per checkpoint).}
\label{tab:tether-shift}
\small
\begin{tabular}{lccc}
\toprule
Shift & $\lambda = 0$ & $\lambda = 1$ & $\lambda = 3$ \\
\midrule
Level 3               & 0.132 & \textbf{0.187} & 0.185 \\
Gripper delay         & 0.645 & 0.682 & \textbf{0.686} \\
Action-frame rotation & 0.557 & \textbf{0.597} & 0.493 \\
\bottomrule
\end{tabular}
\end{table}

\subsection{Demonstration Quantity and Quality}
\label{app:demo-ablation}

\begin{figure}[h]
\centering
\begin{minipage}[t]{0.47\linewidth}
  \centering
  \includegraphics[width=0.75\linewidth]{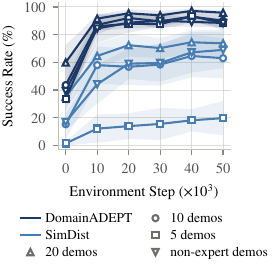}
  \caption{%
    \textbf{Fewer and lower-quality demonstrations on Threading.} Color indicates the method and marker the demonstration set. Shading is $\pm 1$ standard deviation across 10 seeds.
  }
  \label{fig:demo-ablation}
\end{minipage}\hfill
\begin{minipage}[t]{0.47\linewidth}
  \centering
  \includegraphics[width=0.75\linewidth]{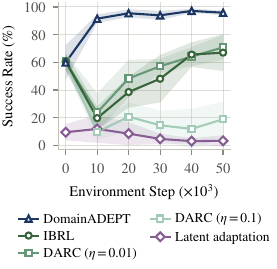}
  \caption{%
    \textbf{Alternative adaptation strategies on Threading.} DARC is built on IBRL and $\eta$ is the weight of its reward correction. Shading is $\pm 1$ standard deviation across 10 seeds.
  }
  \label{fig:alt-adaptation}
\end{minipage}
\end{figure}

All methods receive 20 target demonstrations from a scripted expert. To test how much the results depend on them, we rerun \DomainADEPT and SimDist on Threading with 10 and with 5 demonstrations, and with 20 suboptimal demonstrations collected by a non-expert RL checkpoint.

Fig.~\ref{fig:demo-ablation} shows that both methods degrade with fewer or worse demonstrations, mostly through a lower success rate before adaptation. \DomainADEPT recovers within the first 10k transitions and stays close to its default performance. SimDist is more sensitive and performs poorly when there are only 5 demonstrations. \DomainADEPT outperforms SimDist in every setting, showing that our method is more robust to demonstration quantity and quality.

\subsection{Comparison with Alternative Adaptation Strategies}
\label{app:alt-adaptation}

Adapting the world model is one of several ways to use target data. We compare it on Threading with two alternatives: adapting a latent while freezing the rest of the model~\citep{da2026latent}, and correcting source rewards with domain classifiers (DARC,~\citealp{eysenbach2020off}). Implementation details are in App.~\ref{app:baselines}.

Fig.~\ref{fig:alt-adaptation} shows that \DomainADEPT is well above both. DARC with $\eta = 0.01$ reaches $0.708$, slightly above the IBRL baseline it is built on ($0.67$), while $\eta = 0.1$ reduces success to $0.19$. Latent adaptation reaches $0.034$. Both alternatives rely on assumptions that our shifts do not satisfy.

\begin{wrapfigure}{r}{0.33\textwidth}
\centering
\includegraphics[width=\linewidth]{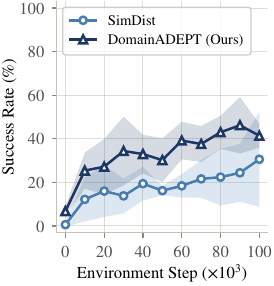}
\caption{%
  \textbf{Pixel experiment on Threading.} \DomainADEPT consistently achieves higher success rates across the evaluated training steps, demonstrating improved sample efficiency.
Curves show the mean over five adaptation runs, each with a disjoint set of 20 target-domain demonstrations, and shaded regions show $\pm 1$ standard deviation across runs. Each point is evaluated over 100 episodes.
}
\label{fig:pixel}
\vspace{-\baselineskip}
\end{wrapfigure}

\paragraph{DARC.} DARC assumes that every transition that is possible in the target domain is also possible in the source domain. This holds for shifts that only remove possibilities, such as a broken joint or an added obstacle, where few transitions are affected. Our shifts change the gripper stiffness and the object mass, which affects every contact step. The classifiers then separate the two domains almost everywhere, and $\Delta r$ becomes a nearly uniform penalty that overwhelms the sparse task reward unless $\eta$ is small.

\paragraph{Latent adaptation.} The method of \citet{da2026latent} re-selects the task latent of a skill-conditioned policy by fitting it to target rewards. It is designed for a source policy whose repertoire already contains the target behavior and for dense rewards that identify the right latent. Neither holds here: the source agent is a single-task expert with no repertoire to select from, and the reward is sparse.

\paragraph{When to adapt what.} These results and App.~\ref{app:shift-ladder} suggest the following guidance. Adapting the world model is preferable when the shift is in the transition dynamics, the source value still ranks states correctly, the target requires behavior that the source policy does not show, and the interaction budget is small. Latent adaptation is preferable when the source is a broad skill-conditioned policy that already contains the target behavior and dense rewards are available, since adaptation then reduces to selecting a skill and needs very little data. Model-free fine-tuning of the actor and critic, including reward-corrected variants such as DARC, is preferable when the budget is large, because its final performance is not limited by model error, and when the value itself must change, as under the hole rotation in App.~\ref{app:shift-ladder}.

\subsection{Pixel-Based Experiment}
\label{app:pixel}

We evaluate \DomainADEPT and SimDist on a pixel-based version of Threading. As shown in Fig.~\ref{fig:pixel}, \DomainADEPT consistently outperforms SimDist throughout training. \DomainADEPT reaches a success rate of approximately 34\% after only 30k environment steps, exceeding the approximately 31\% achieved by SimDist at 100k steps. Its success rate peaks at approximately 46\% at 90k steps and remains higher than that of SimDist at the end of training (41\% versus 31\%). These results demonstrate that \DomainADEPT achieves stronger performance with fewer environment interactions.

\section{Limitations and Future Work}

First, our analysis focuses on adaptation to dynamics shifts under a limited interaction budget, primarily in sparse-reward manipulation tasks. The controlled cross-domain setting allows us to separate value transfer from world-model adaptation, but does not capture the full complexity of physical deployment, including visual discrepancies, sensor noise, and partial observability. Our real-robot experiments cover two tasks with a single adaptation run and 20 evaluation trials per point, and they rely on a simulation scene built to match the real setup so that the remaining gap is mainly in the dynamics. Evaluating \DomainADEPT on more tasks and under larger visual gaps remains an important direction for future work.

Second, value updates perform poorly in our experiments. This result supports freezing the value function under our protocol, but it does not rule out the possibility that value adaptation may become effective with more data or different update strategies. Freezing the value also has a clear limit: the source value remains sufficient when the shift changes how states are reached, but not when it changes which states are good, as with the rotated hole in App.~\ref{app:shift-ladder}, where the value must be relearned in the target domain. Our method also assumes access to target-domain demonstrations for fine-tuning the proposal policy. Relaxing these assumptions, or dynamically adjusting the strength of source-domain regularization during adaptation, are further directions for future work.

Finally, planning and dynamics-model ensembles trade additional computation for improved interaction efficiency in the target domain. Our comparisons control for the target-domain interaction budget rather than the computational budget. Our diagnostic analysis of candidate-policy ranking shows that model ensembles improve planning-relevant predictions near the proposal policy, but this improvement does not necessarily hold over the whole state space. These results suggest that model accuracy should be evaluated in relation to the region searched by the planner, rather than treated as a single global metric.

\end{document}